\documentclass{article} 
\usepackage{iclr2027_conference,times}

\usepackage{amsmath,amsfonts,bm}

\def\eqref#1{equation~\ref{#1}}

\def\1{\bm{1}}

\DeclareMathAlphabet{\mathsfit}{\encodingdefault}{\sfdefault}{m}{sl}
\SetMathAlphabet{\mathsfit}{bold}{\encodingdefault}{\sfdefault}{bx}{n}

\usepackage{hyperref}
\usepackage{url}
\usepackage{graphicx} 
\usepackage{algorithm}
\usepackage{algpseudocode}
\usepackage{booktabs} 
\usepackage{wrapfig}

\title{Characterizing Latent Reasoning Dynamics in LLMs}

\author{
  \makebox[\textwidth][c]{%
    Prateek Humane$^{1,2,}$\thanks{Corresponding author: \texttt{prateek.humane@mila.quebec}} \hspace{6em} Supriyo Chakraborty$^{3,}$\thanks{Corresponding author: \texttt{supriyo.chakraborty@capitalone.com}} } \AND
  \makebox[\textwidth][c]{%
    Atharv Naphade$^4$ \hspace{6em}
    Sabmit Sahu$^3$ \hspace{6em}
    Irina Rish$^{1,2}$
  }
  \\[1em]
  \small
  $^1$Mila – Québec AI Institute \hspace{1.5em}
  $^2$Université de Montréal \hspace{1.5em}
  $^3$Capital One \hspace{1.5em}
  $^4$Carnegie Mellon University
}

\iclrfinalcopy 
\begin{document}

\maketitle

\begin{abstract}



Reasoning in LLMs is typically explained through two distinct mechanisms: the autoregressive generation of discrete tokens, and the looped refinement of a continuous latent state. Both improve performance by increasing inference-time computation, yet the continuous computational dynamics underlying an off-the-shelf, token-based model's reasoning have not been directly observed. We bridge this gap by formalizing token-based reasoning as state transitions over KV-cache prefixes, compressing this high-dimensional space with a KV-cache VAE. Our broader goal is to characterize these reasoning dynamics and better understand the underlying computations driving them. Analyzing the resulting state-space dynamics, we find that standard autoregressive LLMs implicitly perform latent reasoning: their trajectories closely mimic descent over error basins. Specific tokens drive this descent, some rapidly exploiting the error gradient and others escaping local minima to explore. We find trajectories to be relatively stable, quickly recovering their descent path after off-policy perturbations. Applying these mechanistic insights, we causally improve inference-time scaling by optimizing the token-budget tradeoff between trajectory depth and breadth. Specifically, we demonstrate that initializing diverse latent ``random seeds," much like in vanilla gradient descent, steers trajectories toward distinct local minima and yields a larger diversity in correct answers. Finally, we find that RL post-training reshapes the latent space to contain fewer basins, along with faster and more likely convergence to basins correlated with improved performance.

\end{abstract}

\section{Introduction}
\label{sec:intro}

The success of reasoning in large language models (LLMs) is typically explained through two distinct mechanisms: the autoregressive generation of discrete tokens, i.e., chain-of-thought (CoT) reasoning \citep{wei2022cot, nye2021scratchpad, yaoTreeThoughtsDeliberate2023}, and the looped refinement of a continuous latent state \citep{zhuSurveyLatentReasoning2025, haoTrainingLargeLanguage2024, wangHierarchicalReasoningModel2025, jolicoeur-martineauLessMoreRecursive2025, geipingScalingTestTimeCompute2025}. Both improve performance by increasing inference-time computation, yet how they relate remains unresolved.

One line of work questions whether intermediate tokens are faithful traces of computation at all, arguing they instead act as a learned scaffold ~\citep{pfauLetsThinkDot2024, valmeekamSemanticsUnreasonableEffectiveness2025, kambhampati2026positionstopanthropomorphizingintermediate, baherwani2026llmreasoningvisiblechainofthought}. A parallel line shows that models can instead be trained to refine an explicit continuous state by descending a learned energy or attractor basin~\citep{duLearningIterativeReasoning2024, chen2025thinkconsistentlyreasonefficiently, huang2026equilibriumreasonerslearningattractors, jolicoeur-martineauLessMoreRecursive2025}, but this evidence comes entirely from purpose-built recurrent architectures or models retrained specifically for continuous-space reasoning. Crucially, no existing work has studied the continuous computational dynamics underlying an off-the-shelf, token-based LLM during its reasoning.

We bridge this gap by formalizing token-based reasoning as a continuous trajectory of state transitions, where each state is the model's KV-cache prefix at a given generation step. Because this state space is too high-dimensional to analyze directly, we project it into a tractable, low-dimensional coordinate system using a purpose-trained KV-cache VAE. Within this compressed space, a prompt initializes a question-conditioned stochastic dynamical system, and a single chain of thought traces out one realized trajectory of that system. To characterize the underlying mechanics, we measure the latent trajectory against two complementary fields: an {\em error field}, which captures the final-answer error rate estimated via multiple rollouts from a given state and a {\em residual field}, which captures the rate and direction of successive latent transitions. Additionally, we study the impacts of RL post-training by analyzing the changes in latent characteristics on the error fields, and find mechanistic explanations beyond policy sharpening. 
After training on over 1M traces and analyzing over 100k trajectories across three reasoning models, \texttt{DeepSeek-R1-Distill-Qwen-1.5B}, \texttt{Qwen3-4B}, and \texttt{Nemotron-Nano-4B}, we present three primary contributions:

\begin{itemize}
\item {\bf Latent flow in token-based LLMs:} The reasoning dynamics of an LLM are aligned with the descent along local error gradients beyond chance.

\item {\bf Token-level control of the descent:} The model's own vocabulary steers this process where specific phrases systematically align the trajectory with the local error gradient to exploit a solution path, while others move against the gradient to escape a local minimum and explore alternatives.

\item {\bf Causal, inference-time control of token budget:} Token injection and direct latent perturbation confirm these dynamics are causal, not merely correlational. 
Seeding trajectories at different points in latent space, akin to random restarts in gradient-based optimization, drives the model to distinct local minima, improving models pass@k performance via an improved depth--breadth tradeoff for a fixed token budget.

\end{itemize}

\section{Related Work}
\label{sec:related}

Reasoning in large language models has been studied through two disjoint lenses: the semantic fidelity of discrete token generation, and the continuous, iterative refinement of latent states. We sit at their intersection, building on token skepticism, purpose-built latent architectures, and the internalized optimization capacity of transformers.

\paragraph{Faithfulness of CoT:} A growing body of work challenges the assumption that intermediate CoT tokens reflect a model's true internal algorithm. Studies show that semantically meaningless filler tokens can improve reasoning performance, suggesting that intermediate tokens may provide computational benefits beyond their semantic content~\cite{pfauLetsThinkDot2024, baherwani2026llmreasoningvisiblechainofthought}. Moreover, models can produce correct answers from invalid intermediate traces, and training on semantically irrelevant, problem-swapped traces can preserve solution accuracy~\cite{valmeekamSemanticsUnreasonableEffectiveness2025, kambhampati2026positionstopanthropomorphizingintermediate}. Together, these results cast the generated CoT tokens primarily as a mechanism for ``prompt augmentation" expanding the forward-pass compute, rather than an algorithmic report. {\em We take this skepticism as our starting point: if tokens are unfaithful traces, the underlying computation must be measured directly in latent space.}

\paragraph{Latent and Non-Lexical Reasoning Paradigms:} A parallel line bypasses token-level unfaithfulness by training models to reason directly in continuous space. Coconut~\cite{haoTrainingLargeLanguage2024} feeds the final hidden state back as the next input embedding, yielding a superposition of reasoning paths. Chain-of-Superposition operates over convex combinations of vocabulary embeddings~\cite{deng2026llmlatentreasoningchain, zhuEmergenceSuperpositionUnveiling2025}; BoLT treats visible text as a discrete trace of a latent thought process refined via importance reweighting~\cite{ruan2025reasoninglearnlatentthoughts}. Closest to our substrate, KaVa distills a compressed teacher KV-cache into a student, making the KV-cache itself the object generated during latent reasoning~\cite{kuzina2026kavalatentreasoningcompressed}. These paradigms establish that non-lexical reasoning is viable, and that the KV-cache specifically is a usable substrate. However, each technique relies on a custom architecture or a continuous-space retraining objective. They do not measure the latent dynamics already present in a standard, unmodified model. {\em We address this directly: our KV-cache VAE compresses the prefix of an off-the-shelf LLM into a low-dimensional trajectory, with no retraining or change to generation.}

\paragraph{Iterative Refinement, Attractors, and Energy Landscapes:}  Several lines of work model reasoning as iterative refinement in latent space. Tiny Recursion Models (TRM) replace CoT with explicit architectural recursion, outperforming much larger models on combinatorial puzzles through continuous latent updates~\cite{jolicoeur-martineauLessMoreRecursive2025, wangHierarchicalReasoningModel2025}. Equilibrium Reasoners frame weight-tied recurrent models as dynamical systems whose fixed-point residuals proxy for correctness across distinct attractor regimes~\cite{huang2026equilibriumreasonerslearningattractors}. EBM-CoT optimizes latent embeddings via Langevin dynamics on a learned energy surface~\cite{chen2025thinkconsistentlyreasonefficiently}. 
Although these approaches explicitly engineer iterative refinement in the architecture, independent evidence shows that intermediate-answer correctness is linearly decodable from standard LLM's hidden states~\citep{zhangReasoningModelsKnow2025}, suggesting that latent representations encode information about solution quality. This raises the possibility that ordinary CoT generation implicitly navigates a latent error landscape, motivating the question of whether such dynamics emerge without explicit architectural recursion or energy-based optimization. 
{\em We investigate whether these two aspects of iterative refinement emerge in ordinary CoT generation: directional alignment with error descent and slowing near low-error regions. We find evidence for the former, but not the latter: trajectories align with local error descent beyond chance, yet do not reliably slow in low-error regions.}


\paragraph{Mesa-Optimization and Internalized Gradient Descent:} Theoretical work shows transformers can internalize an optimization algorithm within a single forward pass. Trained attention layers can execute single-step or multi-step preconditioned gradient descent for in-context linear regression~\cite{gargWhatCanTransformers2022, akyurekWhatLearningAlgorithm2022, ahnTransformersLearnImplement2023, vonoswaldTransformersLearnIncontext2022, vonoswaldUncoveringMesaOptimization2023}. Looped transformers and linear-attention recurrences have been proven to implement multi-step gradient descent over context~\cite{gatmiry2024, huang2025transformerslearnimplementmultistep}. These results confirm iterative computation can implement gradient descent, but only in linear or synthetic settings, disconnected from ordinary generation in real models. {\em We bridge this gap by providing preliminary empirical evidence that compares token-based CoT with latent iterative descent - connecting theoretical results on internalized optimization to reasoning in real LLMs.}

\begin{figure}[t]
\centering
\includegraphics[width=0.9\textwidth]{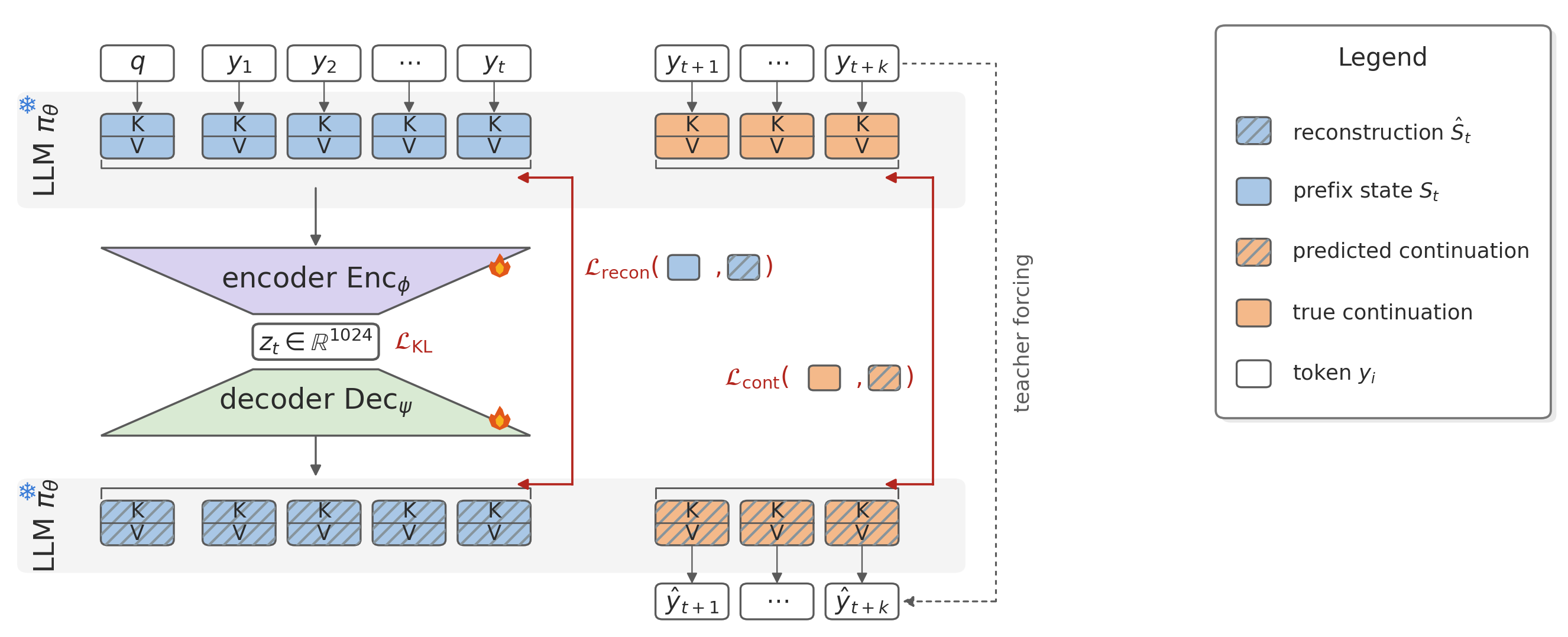}
\caption{\textbf{The KV-cache VAE.} \emph{Top:} the frozen model answers a question, denoted by the prompt $q$, and writes reasoning tokens $y_0$ to $y_{t+k}$. Every token leaves a key-value entry, and the first $t$ entries after the prompt form the state $S_t$ (blue). \emph{Middle:}
the trainable encoder attends over every entry of $S_t$ and returns the
posterior mean $z_t$; the decoder broadcasts $z_t$ back to every position to
reconstruct a cache $\hat S_t$ (hatched). \emph{Bottom:} the same frozen
model is run from $\hat S_t$ on the trace's own next $k$ tokens
(teacher forcing), and the cache it writes is compared with the true
continuation cache (orange). Training minimizes a KL term on $z_t$ ($\mathcal{L}_\text{KL}$), the reconstruction error ($\mathcal{L}_{\text{recon}}$),
and a continuation error ($\mathcal{L}_{\text{cont}}$) which encodes the part of $S_t$ that the trajectory carries forward.}
\label{fig:vae}
\end{figure}

\section{Methods}
\label{sec:methods}

\subsection{Reasoning as a dynamical system on the KV prefix}
\label{sec:state}

We study reasoning as a dynamical system where each trajectory corresponds to a single CoT. For a prompt $q$, let $y_{1:t}$ denote the first $t$ tokens
generated after the \texttt{<think>} tag, and let $T$ be the index at which
the model emits \texttt{</think>}. We index time by $t$, so that $t=0$ is the
state after the prompt, chat template, and opening tag have been
processed, but before any reasoning token is written. The \emph{state} of an
autoregressive transformer at time $t$ is its KV cache over the prefix,
\begin{equation}
  S_t = (K_{\le t}, V_{\le t}) \in \mathbb{R}^{(|q| + t) \times D_{\mathrm{KV}}},
  \qquad
  D_{\mathrm{KV}} = 2\, L\, H_{\mathrm{kv}}\, d_{\mathrm{head}}
  \label{eq:state}
\end{equation}

where $L$ is the number of layers, $H_{\mathrm{kv}}$ the number of key--value
heads and $d_{\mathrm{head}}$ the head dimension. $S_t$ is a \textit{Markov state}:
in a standard LLM, the next-token distribution, and hence everything the model will do next, is a function of $S_t$ alone. One autoregressive step samples a token
$y_{t+1} \sim \pi_\theta(\cdot \mid S_t)$ and appends its keys and values,
\begin{equation}
  S_{t+1} = F_\theta(S_t, y_{t+1}), \qquad y_{t+1} \sim \pi_\theta(\cdot \mid S_t)
  \label{eq:step}
\end{equation}

\begin{wrapfigure}{h}{0.55\textwidth}
    \centering
\includegraphics[width=0.55\textwidth, height=1.8in]{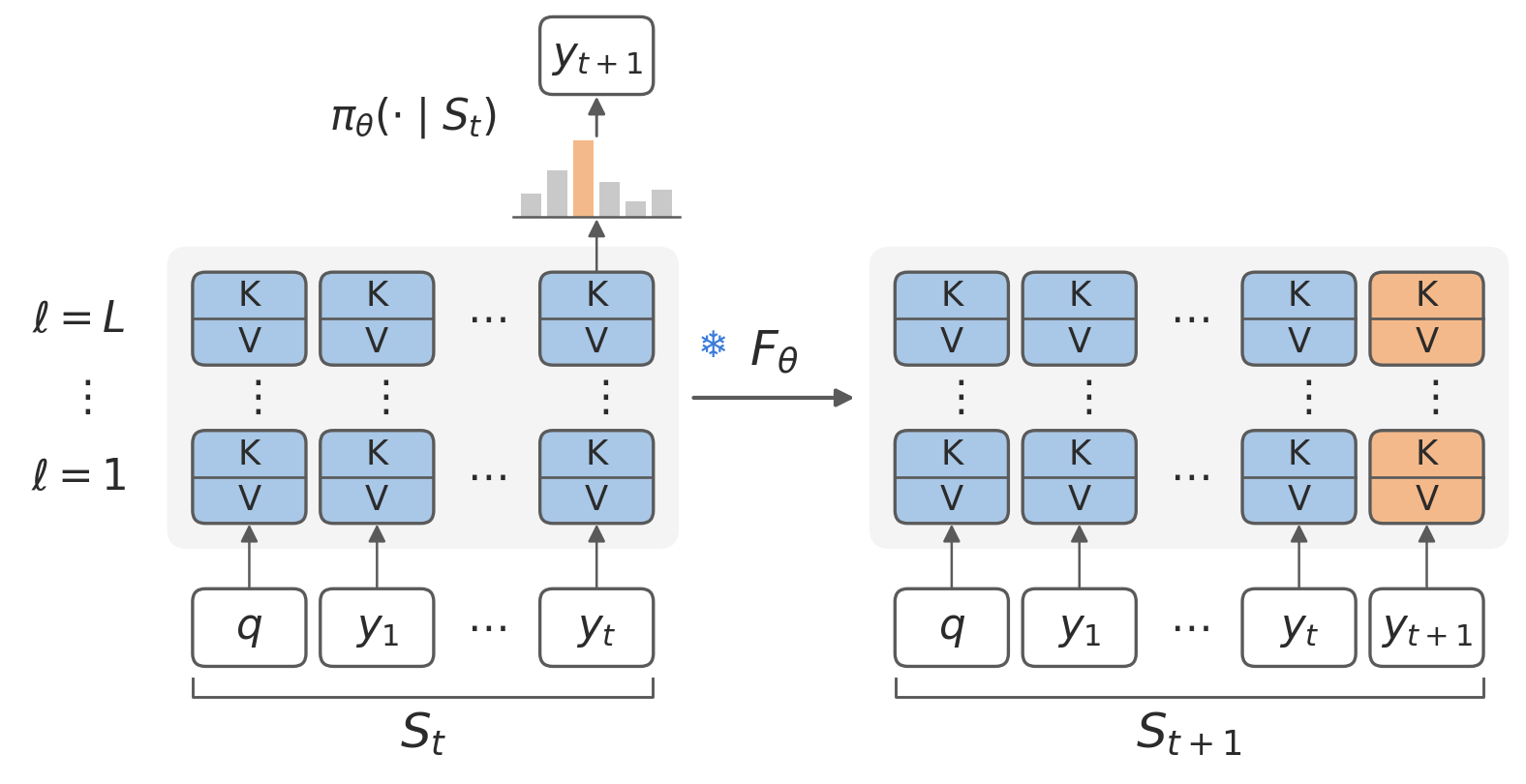}
\vspace{-20pt}
\caption{State $S_t$ (Eq. \ref{eq:state}) and transition (Eq. \ref{eq:step}) of a trajectory in our dynamical system visualized.}
\vspace{-10pt}
\label{fig:kv_dynamics_picto}
\end{wrapfigure}

where $F_\theta$ runs one forward pass of the frozen model on $y_{t+1}$ and
appends the resulting keys and values to the cache. We write
$F_\theta(S_t, y_{t+1:t+k})$ for $k$ such steps in sequence, so that
$S_{t+k} = F_\theta(S_t, y_{t+1:t+k})$ for any cache $S_t$ and token sequence.
\footnote{i.e., a teacher-forced forward pass of the frozen model over $y_{t+1:t+k}$ with $S_t$ as the cached prefix.}

A prompt therefore selects a question-conditioned stochastic dynamical
system on the space of prefixes, and a single chain of thought is one
trajectory $S_0, S_1, \ldots, S_T$ of that system where token sampling introduces stochasticity in the flow. We call the dynamics
inside the \texttt{<think>} region \emph{reasoning}, and restrict every
analysis in the paper to it.

\paragraph{A fixed-dimensional coordinate.}
The difficulty with $S_t$ as a state is that it grows with $t$, so it is extremely high dimensional and there is no clear shared coordinate system to analyze. We therefore need to learn a compression $z_t = \mathrm{Enc}_\phi(S_t) \in \mathbb{R}^{d}, \mbox{ where } d = 1024$
and study the dynamics in the coordinate $z$. All fields, speeds and
directions in this paper are measured on $z_t$.

\subsection{The KV-cache VAE}
\label{sec:vae}

\paragraph{Why a VAE?}
We require the following desiderata for encoding $z_t = \mathrm{Enc}(S_t)$.
\textbf{(i)~Past encoding.} A decoder recovers the full cache prefix,
$\mathrm{Dec}(z_t) \approx S_t$, so a latent can be written back into the
model. \textbf{(ii)~Future encoding.}
 $ P(S_{>t} \mid S_t) \;\approx\; P(S_{>t} \mid \mathrm{Dec}(z_t) )$
Under this condition, the dynamics on $z$ are \emph{Markov}, and the
probability of a correct answer becomes a function of $z_t$ alone.
Compression is lossy and reconstruction discards information by norm distance, not by relevance, so (ii) does not follow from (i). Here we explicitly try to ensure that information that guides the trajectory is not discarded. \textbf{(iii)~Geometry encoding.} 
Latents should be defined over a smoothed surface so that nearby latents decode to plausibly nearby KV-caches. 

We address these conditions by \textbf{(i)} a KV-cache reconstruction loss term; \textbf{(ii)} a continuation loss term which runs the frozen model from
$\mathrm{Dec}(z_t)$ and compares its next $k$ steps with the trace's own
(Section~\ref{sec:objective}); and \textbf{(iii)} a KL term trains the decoder on a neighbourhood of every $z_t$ rather than on the point alone. 
Thus, our encoder should be transformer-architecture based to attend over the whole prefix, since a statistic sufficient for (i) or (ii) must see all of $S_t$. And we use a VAE to ensure the neighborhood around $z_t$ are also meaningful KV-caches.

\paragraph{Why not use text or a hidden state?}
Two cheaper summaries of the state are commonly used rather than an autoencoder. 
The first is the text $y_{1:t}$ itself. Text is a very lossy summary of $S_t$, and each token does not capture the state of the full trace. Additionally, a significant body of work has warned that chain of thought is not a faithful account of the computation that produced it \mbox{\citep{turpinLanguageModelsDont2023, chen2025reasoningmodelsdontsay, palod2026evaluatingfalsetrustengendered}}. 
The second commonly used summary state is a single late-layer hidden state $h_t^{(\ell)}$ at the current
token position $t$. This state is richer than tokens because self-attention in all the previous and current layers has already mixed the information from the prefix into the hidden state. However, the next-token prediction objective only requires $h_t^{(\ell)}$ to carry information to optimize for the next token; information the model will attend to later can remain at earlier positions and never pass through it \citep{ustaomerogluInternalPlanningLanguage2026}. Consistent with this, in Figure~\ref{fig:4_fields} the dynamics of $h_t^{(\ell)}$ show none of the
structure that the full-state coordinate does. 
Both proxies assume in advance that the part of the model's latent computation that affects the rest of the trace happens to be stored in one vector or one string. We do not want our conclusions to rest on that assumption, so we instead learn a compression of the full state under an explicit objective.


\paragraph{Architecture.}
The encoder ($\mathrm{Enc}_\phi$) and decoder ($Dec_{\psi}$) are 6-layer bidirectional Transformers. The encoder is fed the full KV cache $S_t$, a learned \textsc{cls} token aggregates the prefix, and linear heads on its output give the posterior:
\begin{equation}
  q_\phi(z \mid S_t) = \mathcal{N}\big(\mu_\phi(S_t),\,
  \operatorname{diag}\sigma^2_\phi(S_t)\big),
  \qquad \mu, \log\sigma^2 \in \mathbb{R}^{1024}
\end{equation}
We take the posterior mean as the latent state which we will use for analysis,
\begin{equation}
  z_t := \mu_\phi(S_t) = \mathrm{Enc}_\phi(S_t),
  \label{eq:zt}
\end{equation}
so the coordinate is a deterministic function of the prefix. The decoder $\mathrm{Dec}_\psi$ broadcasts one latent to all cached positions and reconstructs a full cache $\hat S_t = \mathrm{Dec}_\psi(z)$ of the same shape
as $S_t$, where $z$ is the sampled latent in training and $z_t$ at analysis
time.

\paragraph{Training objective.}
\label{sec:objective}
The loss is a $\beta$-VAE on the cache plus a continuation term, $\mathcal{L}_{\mathrm{cont}}$,
\begin{equation}
  \mathcal{L}
  = \underbrace{\lVert \hat S_t - S_t \rVert^2}_{\mathcal{L}_{\mathrm{recon}}}
  + \beta\, \underbrace{\mathrm{KL}\big(q_\phi(z \mid S_t)\,\|\,\mathcal{N}(0, I)\big)}_{\mathcal{L}_{\mathrm{KL}}}
  + \mathcal{L}_{\mathrm{cont}},
  \label{eq:loss}
\end{equation}
The first two terms address desiderata (i) and (iii). For (ii), we split the  continuation loss into two terms:
\begin{equation}
  \mathcal{L}_{\mathrm{cont}} = \gamma_{\mathrm{tf}}\,
    \underbrace{\big\lVert F_\theta(\hat S_t, y_{t+1:t+k}) - S_{t+k} \big\rVert^2}_{\mathcal{L}_{\mathrm{tf}}}
  + \gamma_{\mathrm{gen}}\,
    \underbrace{\big\lVert F_\theta(\hat S_t, \hat y_{t+1:t+k'}) - S_{t+k'} \big\rVert^2}_{\mathcal{L}_{\mathrm{gen}}}
  \label{eq:cont}
\end{equation}
The two terms differ only in where the continuation tokens come from. The teacher-forced
term, $\mathcal{L}_{\mathrm{tf}}$, takes the trace's original $k$ tokens $y_{t+1:t+k}$. The generative term, $\mathcal{L}_{\mathrm{gen}}$, 
lets the model autoregressively generate $k'$ tokens $\hat y_{t+1:t+k'}$ greedily starting from $\hat S_t$, with a straight-through estimator. 
We tried different variants of continuation loss before arriving on the above terms (Appendix~\ref{app:losses}).

\subsection{VAE validity}
\label{sec:vae-validity}
Before analyzing dynamics in $z$, we check that the trained VAE meets
desiderata (i)--(iii). For most metrics we check against a \emph{resampled} baseline: another
trace of the same problem, or a resampled continuation of the same prefix,
which is the natural scale of variation the encoder must beat. The decoded
cache $\hat S_t$ should be closer to $S_t$ than another trace is at the same
depth; the frozen model run from $\hat S_t$ should track the true continuation
more closely than a resampled one; and generating from $\hat S_t$ should \emph{solve
the problem about as often as the true prefix does}.
Finally, since $z_{t+1}$ is a fresh
encoding of $S_{t+1}$ rather than a function of $z_t$, we test closure directly:
states from different traces that pass close in $z$ should diverge over the next
$o$ tokens no faster than two resamples of an identical prefix, and far slower
than unrelated states at the same depth. We find this holds (Appendix~\ref{app:vae-validity}),
so we treat $z$ as an approximate state. Full results are in
Appendix~\ref{app:vae-validity}, Table~\ref{tab:vae_validity}.

\subsection{Two manifolds over the latent}
\label{sec:fields}

Latent reasoning models are trained so that their state descends an energy,
$\dot x = -\nabla E(x)$, refining a solution and settling at a minimum. With
$z$ validated as an approximate state, we explore whether the observed dynamics of a token model are consistent with the same picture. To make the comparison concrete, we define an \emph{error landscape}, the task error the
model would incur if it stopped at $z$, and a \emph{flow}, how the model actually evolves $z$. The equilibrium claim is that the two coincide:
the flow points down gradients and slows at minima. 

\paragraph{The error field.}
We measure the energy of a state $S_t$ as how often the model answers
wrongly if reasoning stops there: append \texttt{</think>}, sample the
answer $16$ times at temperature $0.6$, and grade the boxed answer,
\begin{equation}
  E(S_t) = 1 - P_\theta\big(\mathrm{correct} \mid \text{force close at } S_t\big).
  \label{eq:error}
\end{equation}
Probing a dense grid of depths along every trace gives,
for each problem, a scattered sample $\{(z_i, E_i)\}$ over its own state
cloud, and every statistic below is computed from that sample. For
visualization only, we project a problem's states onto their top two
principal components and smooth $E$ with a Gaussian kernel.

\paragraph{Comparing speed.}
Latents are stored every $\Delta = 4$ reasoning tokens. For a step from
$z_t$ to $z_{t+\Delta}$ we write
\begin{equation}
  \Delta z_t = z_{t+\Delta} - z_t, \qquad
  v_t = \lVert \Delta z_t \rVert / \Delta, \qquad
  u_t = \Delta z_t / \lVert \Delta z_t \rVert
\end{equation}
for the displacement, speed and unit direction.
We test if $v_t$ is low when $E(S_t)$ is low, especially across traces at a similar depth $t$.

\paragraph{Comparing direction.}
Our hypothesis also predicts that $u_t$ points down $E$, which requires
$\nabla E$ at the step. The samples $\{(z_i, E_i)\}$ are sparse, so we
compute an estimate of the gradient locally. States are projected onto the top $k = 32$
principal components of the problem's own cloud ($98\%$ of variance), and
at the step midpoint $x_t = \tfrac12(z_t + z_{t+\Delta})$ we fit a plane to
the probed values near $x_t$ by kernel-weighted least squares,
\begin{equation}
  (\hat a, \nabla \hat E(x_t)) = \arg\min_{a,\, b}
  \sum_j w_j \big(E_j - a - b^{\top}(z_j - x_t)\big)^2,
  \qquad
  w_j = \exp\!\big(-\lVert x_t - z_j \rVert^2 / 2h^2\big),
  \label{eq:localgrad}
\end{equation}
taking the fitted slope as the local gradient. With uniform weights this is the global linear fit of $E$ on $z$; the kernel makes it local. The bandwidth $h$ is twice the median nearest-neighbour distance among the
probed states, so it adapts to each problem's cloud. Traces used to estimate gradients are held out from any analysis. The alignment of a step with descent is
\begin{equation}
  a_t = \cos\big(u_t, -\nabla \hat E(x_t)\big),
  \label{eq:align}
\end{equation}
We check if and when the cosine alignment is high. 

\subsection{Interventions}
\label{sec:interventions}


The measurements defined thus far are all observational. To check that the interpretation they support is causal, we intervene in two ways, and observe how trajectories evolve: \textit{token injections} perturb states by sampling off-policy tokens; \textit{latent perturbations} move the state in a direction in latent space.

\paragraph{Token injections.}
In Eq.~\ref{eq:step} the policy $\pi_\theta$ chooses the token which influences the next state, so the policy is one way to control the direction of the flow. To test how much of the observed direction is controlled by the policy's sampled tokens, we replace tokens over a given window. A parent trace is cut at depth $t_c$, the next $W = 64$ tokens are drawn from a substitute sampler $\nu$,
\begin{equation}
  \tilde y_{t_c+1:t_c+W} \sim \nu, \qquad
  S_{t_c+W} = F_\theta\big(S_{t_c}, \tilde y_{t_c+1:t_c+W}\big),
  \label{eq:inject}
\end{equation}
after which tokens go back to being generated by $\pi_\theta$ for the
rest of the trace. Perurbation sources range from the model's own policy at higher temperatures, to tokens copied from another problem's trace at the same fractional depth (fluent but about the wrong problem), to tokens drawn uniformly from the vocabulary (no semantics at all). We measure how the dynamics change when the sampling model $F_\theta$ is increasingly off policy.

\paragraph{Latent perturbation.}
To perturb in latent directions, we add only the change the decoder attributes to the displacement, to minimize capturing changes in KV from reconstruction error.
\begin{equation}
  S_t \;\leftarrow\; S_t + \big[\mathrm{Dec}_\psi(z_t + \delta v) - \mathrm{Dec}_\psi(z_t)\big],
  \label{eq:decode-diff}
\end{equation}
Here $v$ is a unit direction and $\delta$ a displacement size in latent units. Directions are drawn inside the top $k = 8$ principal components of the global state cloud. In a non-convex energy landscape, different initializations converge to distinct local minima. We generate $B$ traces with perturbations to their initial KV entries which we denote as \textbf{Latent seeds} to enforce variants of gradient descent algorithms. 
\begin{figure}[t]
\centering
\includegraphics[width=0.9\textwidth]{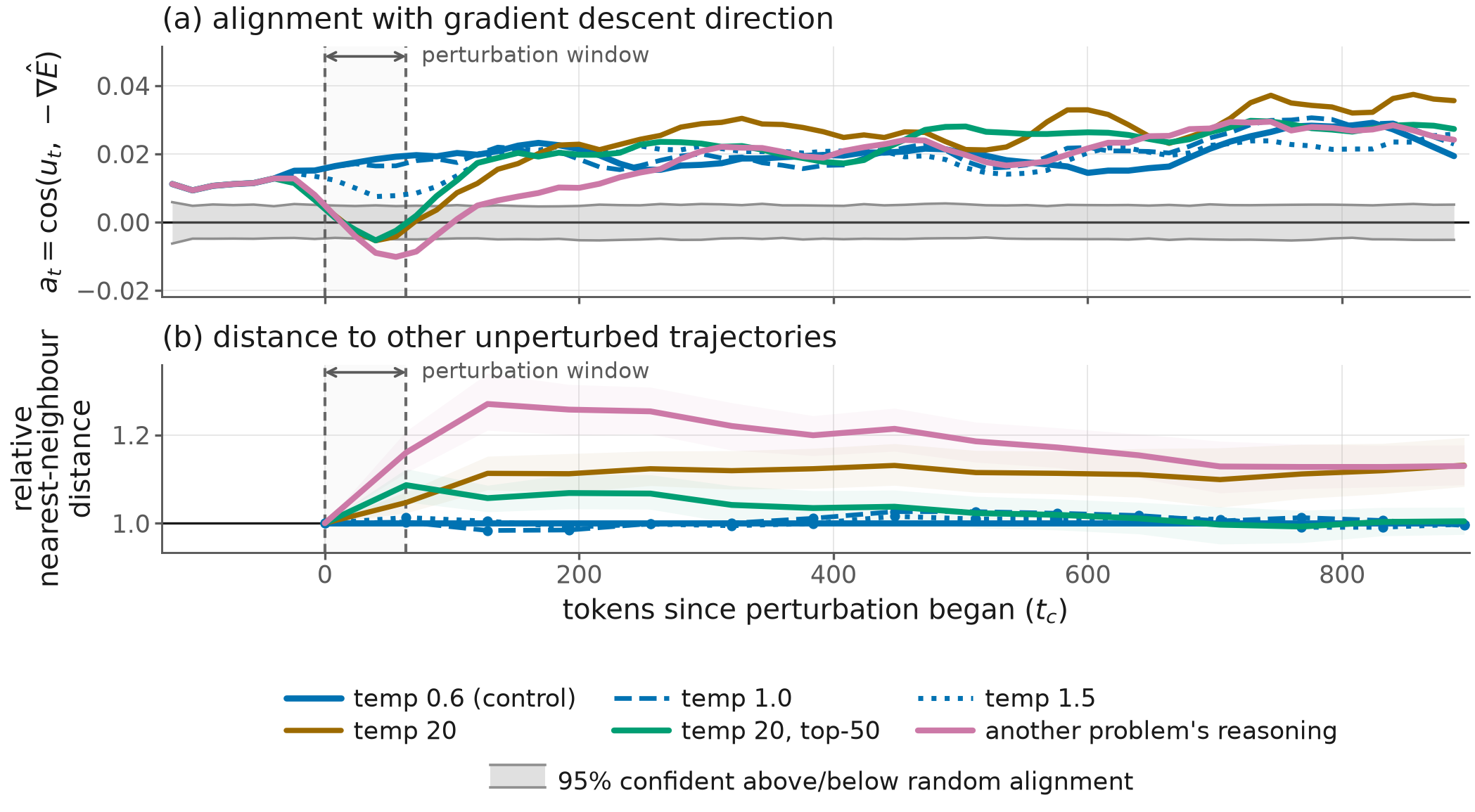}
\vspace{-5pt}
\caption{\textbf{How token perturbations displace the reasoning state.} Traces are perturbed by splicing in $64$ tokens from various sources. The $x$-axis is reasoning tokens since the perturbation window began.
\textbf{(a)} 
Alignment $a_t$ of each latent step with the local
error gradient (Eq.~\ref{eq:align}). Lower temperature tokens descend the gradient, while content-irrelevant tokens move orthogonal to the gradient.
\textbf{(b)}  Distance to the nearest unperturbed trajectories at matched depth, relative to the matched control (Eq.~\ref{eq:cloud}); $1$ means indistinguishable from an unperturbed trace.  Noise from the policy's own
vocabulary is forgotten within a few hundred tokens while wrong-problem reasoning and random tokens leave the state permanently displaced.}
\label{fig:perturb_grad}
\end{figure}

\subsection{Experimental setup}
\label{sec:setup}
We study three reasoning models, \texttt{DeepSeek-R1-Distill-Qwen-1.5B} (\emph{R1-1.5B}), \texttt{Qwen3-4B} and \texttt{Llama-3.1-Nemotron-Nano-4B} (\emph{Nemotron-4B}), each with its own KV-cache VAE trained on its own traces of math problems (Appendix~\ref{app:kv_vae}). Analyses run in five \emph{settings}: R1-1.5B on MATH-500, GPQA-Diamond \citep{rein2023gpqagraduatelevelgoogleproofqa} and StateBench, a state-tracking task \citep{petty2026finegrainedhierarchybenchmarkstate}; and Qwen3-4B and Nemotron-4B on MATH-500. 
Each setting uses $32$ problems, excluding any the model solves without reasoning or never solves, since both have flat error fields (Appendix~\ref{app:analysis_details}).

\section{Results}
\label{sec:results}

\subsection{Direction: the policy sets the direction of the flow}
\label{sec:direction}
Averaged over all steps, the flow descends E. This is expected, since reasoning raises accuracy so $E$ must fall along the traces. The informative question is what produces the alignment. If intermediate tokens are units of compute whose content matters little \citep{pfauLetsThinkDot2024,valmeekamSemanticsUnreasonableEffectiveness2025}, then $W$ tokens from any source should move the state the same way. Following Eq.~\ref{eq:inject}, we replace $\pi_\theta$ by a substitute token sampler $\nu$ for a window of $W = 64$ tokens and then return control to $\pi_\theta$.

\paragraph{Gradient alignment falls when sampling off policy tokens.}
Figure~\ref{fig:perturb_grad}a shows $a_t$ during the perturbation window for R1-1.5B, MATH-500 (all five settings in Appendix Figure~\ref{fig:grad_align_overview}). Tokens sampled from $\pi_\theta$ keep descending,
but as temperature increases, the gradient alignment gets closer to orthogonal. Off-policy tokens, whether from fluent reasoning traces of another problem, or from high entropy random sampling all fall to orthogonal or worse alignment.
The same holds across all five settings  (Appendix Figure~\ref{fig:grad_align_overview}) where control's alignment is above chance (95\% CI above zero), while every off-policy source is at chance or below (Table~\ref{tab:direction_during}, Figure~\ref{fig:grad_align_overview}).

Throughout reasoning, the model generates more tokens and it often gets closer to the right answer, so alignment with the error gradient could really be alignment with depth. To account for this, we split $a_t$ into a depth part and a beyond-depth residual (Appendix Eq.~\ref{eq:split}). Roughly half or more of $a_t$ lies in the residual (Appendix Table~\ref{tab:depth_share}), so the descent is not purely in the direction aligning with the depth field. Additionally, during the perturbation window, the depth part stays aligned, as more tokens are sampled with each step, but off-policy tokens push the residual up the error gradient by more than the depth part, causing the total alignment to fall at or below zero (Appendix Figure~\ref{fig:decomp_local}).



\paragraph{Alignment resumes with the policy, although the state may have changed.} 

Once $\pi_\theta$ resumes, every source descends again within about $100$ tokens (Figure~\ref{fig:perturb_grad}a, right of the window). The same holds in all five settings: after the window each source's alignment is $70$--$125\%$ of the control's, with 95\% CI above zero in all but one case (Table~\ref{tab:direction_after}).

Although every arm descends again after the perturbation, they do not perform equally. Temperatures $1.0$, $1.5$ and the top-$50$ arm match the controls final accuracy, while another problem's reasoning and random tokens perform $.08$ worse.
Figure~\ref{fig:perturb_grad}b explains why. For a perturbed trace with
sampler $\nu$ we measure, at each depth $t$, how far its state sits from
the problem's unperturbed trajectories $r \in R$,
\begin{equation}
  d_\nu(t) = \frac{1}{10}\sum_{r \in \mathrm{NN}_{10}(t)} \lVert z^\nu_t - z^r_t \rVert,
  \qquad \text{plotted as } d_\nu(t) / d_{\mathrm{ctrl}}(t),
  \label{eq:cloud}
\end{equation}
a value of $1$ means the state is as close to normal trajectories as a normal trajectory is. 

Tokens the policy would never write disrupt the continuation of the flow by polluting the KV cache. Although the state doesn't move much, because random changes to the KV cache are not absorbed by the encoder, by the end of the perturbation window ($1.04$), the flow is disrupted and it does not return to the unperturbed region of states. 

Tokens from another trace perturb the trajectory the most. Tokens come from the policy and carry reasoning content that is kept in the state. So the reasoning state has genuinely changed and the model continues from a confused position. 

In contrast, nonsense tokens that come from the models policy neither pollute the KV cache, nor get absorbed in the reasoning state, and so the flow remains undisturbed and they return back to the same region as non-perturbed states.

Where final accuracy reports one number per arm, the trajectory around the perturbation shows when and how the state was changed, separating content from noise. Only on-policy, on-topic tokens make progress; in-support content-free tokens are harmless; wrong-topic and out-of-support tokens permanently corrupt the state.


\begin{figure}[t]
\centering
\includegraphics[width=\textwidth]{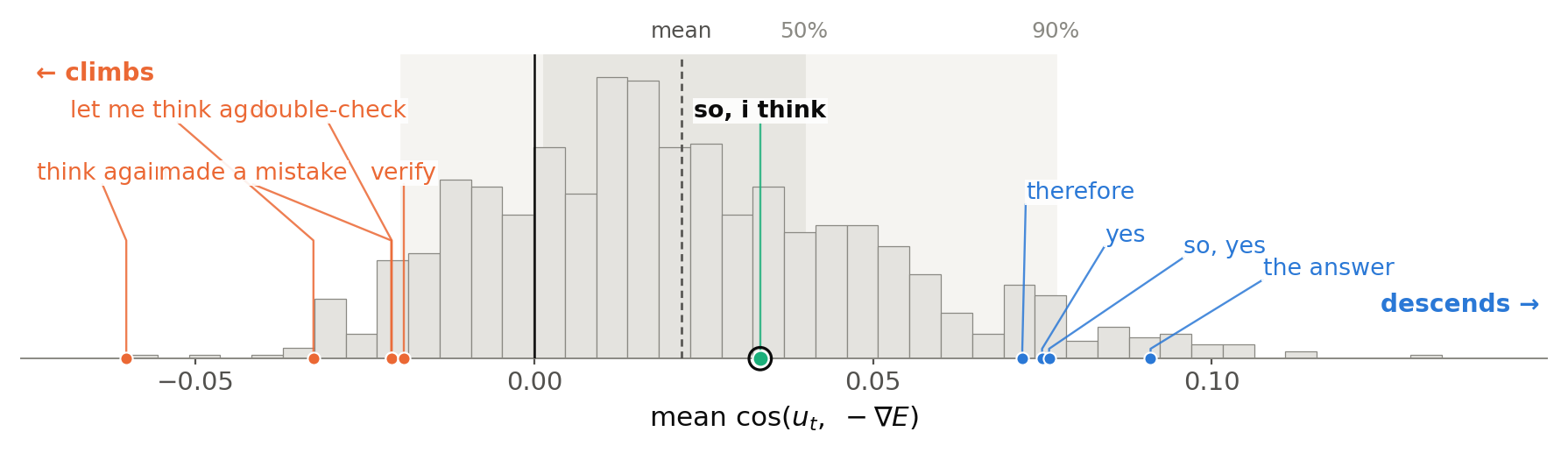}
\vspace{-20pt} 
\caption{\textbf{Phrases that most consistently move the state up or down gradients.} For each phrase, the average direction of the latent step is compared to the local gradient, across problems. Most steps go downhill and the phrase \emph{so, i think} is near average. Checking phrases go uphill, committing phrases downhill. Shown are a few of the phrases with the largest average effect in either direction.}
\vspace{-10pt} 
\label{fig:tokenscan}
\end{figure}

\begin{figure}[h]
    \centering
    \includegraphics[width=\linewidth]{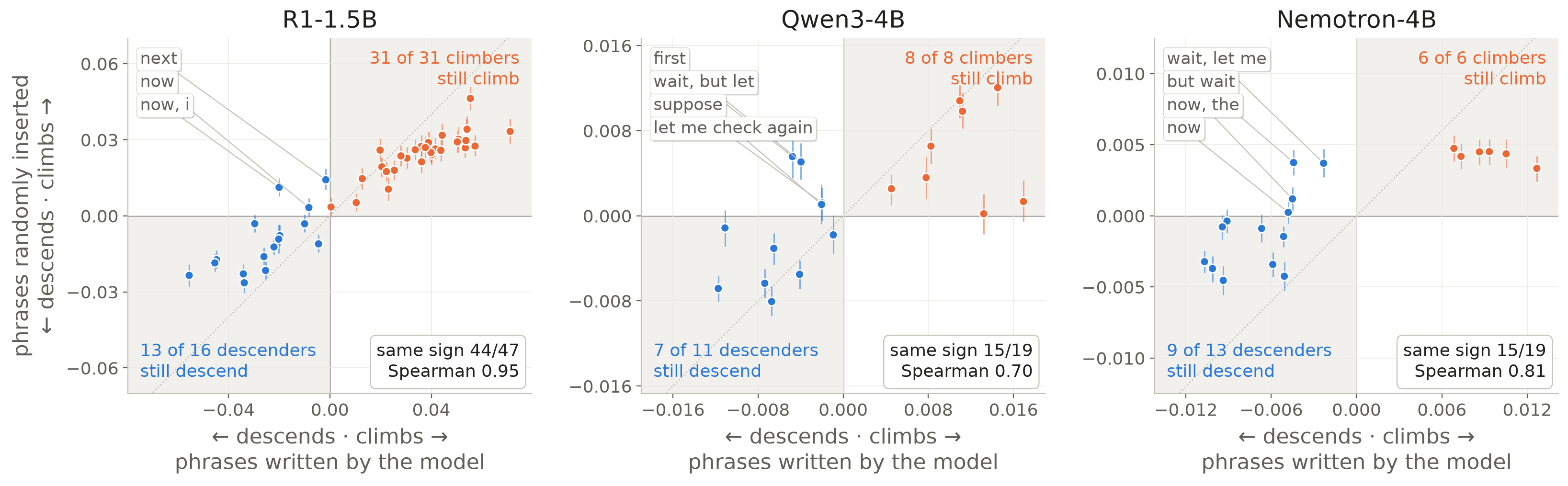}
    \caption{\textbf{Inserted phrases move the state in the same way as when the model writes them.} Sentence starters with a consistent effect on one set of problems are inserted at random sentence starts in held-out problems. Both axes are relative to a random sentence starter from the same trace. The sign is preserved for 44/47, 15/19 and 15/19 phrases. All flips are weakly descending phrases (which are boxed and labeled in the figure).}
  \label{fig:inject_sstart_main}
\end{figure}

\paragraph{Controlling exploration and exploitation.}
We find that the model has leveraged particular token semantics to control which direction to move in. Scoring each step by the phrase it contains, some phrases such as \emph{think again} systematically travel up gradients to explore (climbs on $71\%$ of its steps), while others like \emph{hence} travel down gradients (on $80\%$ of steps) exploiting  (Figure~\ref{fig:tokenscan}). 
We identify such phrases in all five settings (Appendix~\ref{app:token_scan}). To test whether they cause the movement rather than merely correlate with it, we insert them at random sentence starts in held-out problems and find that they move the state in the same direction as when the model writes them (Figure~\ref{fig:inject_sstart_main}).


Thus, the model can \textit{\textbf{(i)} check where it is}: intermediate-answer correctness $E(S_t)$ is linearly decodable from its internals \citep{zhangReasoningModelsKnow2025};
\textit{\textbf{(ii)} Decide when to backtrack}: backtracking is steered by a linear direction in activation space
\citep{venhoffUnderstandingReasoningThinking2025}; \textbf{(iii)} And from our result, backtracking moves the state up $\nabla E$ and committing moves down it.
The model therefore has every mechanism of a simple feedback controller for exploration and exploitation; whether it wires them together is not established here.

\subsection{Speed: the flow slows with depth, not with the landscape}
\label{sec:speed}

\begin{wrapfigure}{h}{0.5\textwidth}
    \centering
\includegraphics[width=0.5\textwidth]{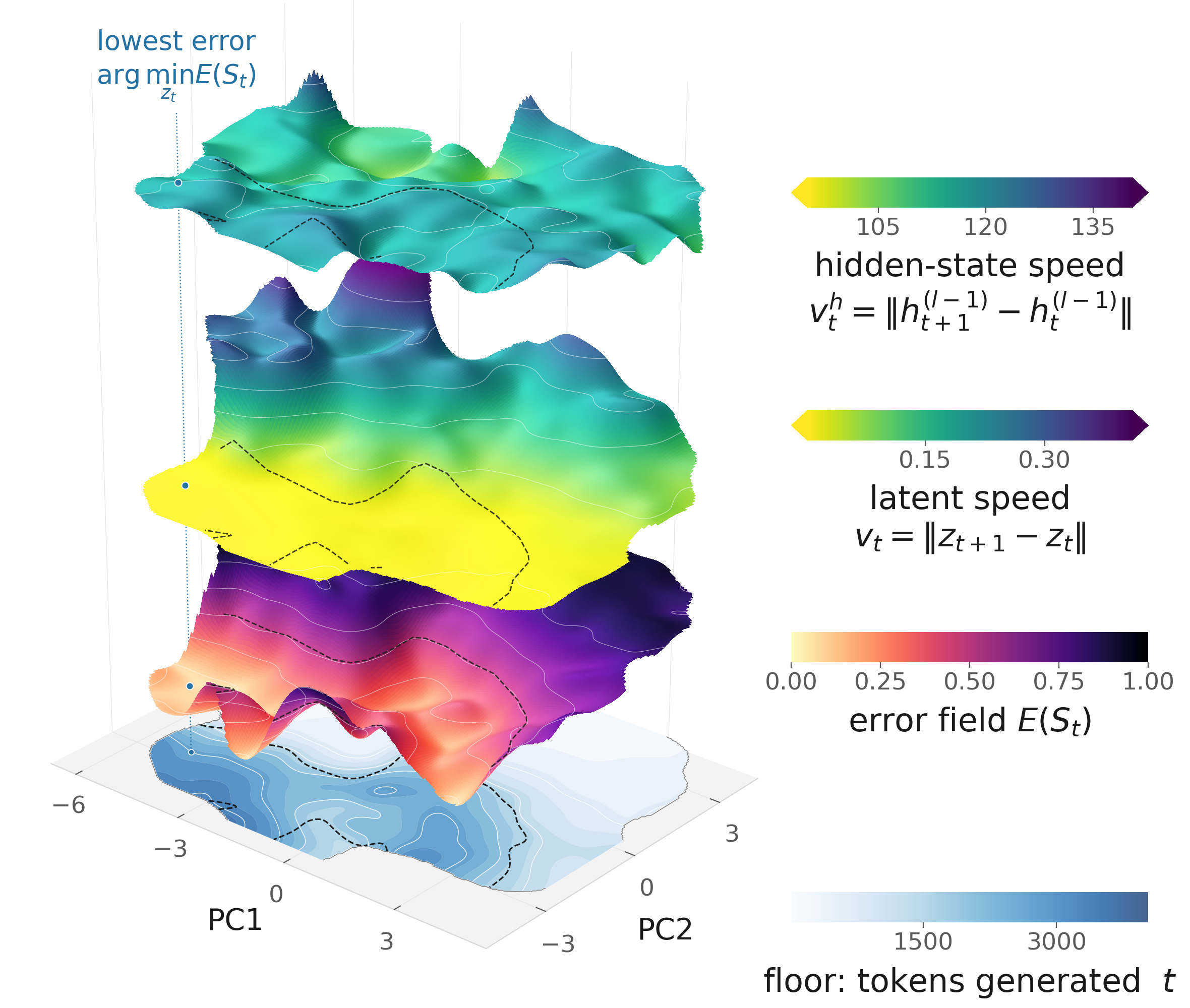}
\vspace{-10pt}
\caption{\textbf{Four fields for a single problem}, over the top two PCA components ($43\%$ variance) of the latent state $z_t$. Bottom to top: (i)~tokens generated $t$; (ii)~error rate when the answer is forced, $16$ resamples; (iii)~latent speed $v_t$; (iv)~hidden-state speed $v^h_t$. Latent speed is smooth and correlated with error, $\rho(v_t, E_t) = +0.75$, and with depth, $\rho(v_t, t) = -0.96$. Using the hidden-state as a latent, the speed is correlated with neither, $\rho(v^h_t, E_t) = -0.22$, $\rho(v^h_t, t) = +0.28$ (same fig in its own coordinates, Fig.~\ref{fig:fields_side_stack}).}
\vspace{-25pt}
\label{fig:4_fields}
\end{wrapfigure}

The speed prediction fails. Over a problem's states the latent speed $v_t$ forms a smooth field that resembles the error field, while a raw hidden state's speed is structureless (Figure~\ref{fig:4_fields}), but the resemblance is carried by depth. 
In all five settings, depth alone predicts $\log v_t$ out of sample with $R^2 = 0.80$--$0.91$, and adding the error $E$ gives no further gain ($\Delta R^2 \le 0.001$; Table~\ref{tab:speed_clock}).

The flow therefore has one property of energy descent but not the other: the policy steers the state down the error gradient (Section~\ref{sec:direction}), but the flow does not slow where the error is low. This is consistent with the observation that these models overthink and do not stop when they have the answer \citep{zhangReasoningModelsKnow2025}.

Figure~\ref{fig:residual_bxd} shows the consequence for test-time scaling: if speed tracked the landscape,
its contours over depth and breadth would follow those of best-of-$B$ error, which fall steeply with $B$ as more restarts find a solution. Instead the speed contours are nearly flat in $B$; every trace slows on
the same schedule whether or not it has arrived.

It is not necessarily true that the speed of latent updates should slow down as the model becomes more confident. It is entirely possible that model confidence has no relation to latent speed. However, if we want reasoning models to behave more like latent reasoning models, this could be part of the objective, and doing so may improve inference time scaling.

\subsection{Causal Intervention Algorithms}
\label{sec:algos}

With the understanding that trajectory \textit{flow} is guided by the error manifold, we design an algorithm which we expect to improve diversity of answers by settling at different local minima. We take inspiration from gradient descent where initial seeds have a significant impact on final states, and causally intervene, perturbing the model state $S_0$ in 8 orthogonal directions before continuing generation (See Methods \ref{sec:interventions}). We find that across models, this method indeed improves answer diversity, beyond standard temperature sampling, as well as the majority of existing methods (Table~\ref{tab:model_performance}). We believe this provides further evidence in support of our descent framework, and that we are indeed observing dynamics over a meaningful latent space.

\begin{table}[htbp]
\centering
\caption{Comparison of baseline temperature sampling versus latent seeds across models. 
Cells marked in bold indicate latent-seed pass@8 and distinct-answer scores that match or exceed the baseline and all 10 other SoTA diversity methods we compare against (full results are in Appendix Tables \ref{tab:baselines_full}, \ref{tab:baselines_qwen3}, and \ref{tab:baselines_nemotron}).}
\label{tab:model_performance}
\small
\setlength{\tabcolsep}{3.5pt}
\begin{tabular}{ll ccc ccc}
\toprule
& & \multicolumn{3}{c}{\textbf{Baseline ($T = 0.6$)}} & \multicolumn{3}{c}{\textbf{Latent Seeds}} \\
\cmidrule(lr){3-5} \cmidrule(lr){6-8}
\textbf{Model} & \textbf{Dataset ($n$)} & \textbf{pass@1} & \textbf{pass@8} & \textbf{distinct} & \textbf{pass@1} & \textbf{pass@8} & \textbf{distinct} \\
\midrule
\textbf{Qwen3-4B} & MATH-500 (32) & 0.876 & 0.921 & 1.15 & 0.837 & \textbf{0.953} & 1.42 \\
                  & AMC23 (40)    & 0.887 & 0.981 & 1.09 & 0.830 & 0.969 & 1.32 \\
                  & GSM8K (100)   & 0.939 & 0.958 & 1.09 & 0.919 & \textbf{0.965} & 1.17 \\
\midrule
\textbf{Nemo-Nano} & MATH-500 (32) & 0.814 & 0.878 & 1.09 & 0.832 & \textbf{0.938} & \textbf{1.19} \\
                   & AMC23 (40)    & 0.807 & 0.937 & 1.00 & 0.705 & 0.931 & \textbf{1.28} \\
                   & GSM8K (100)   & 0.913 & 0.956 & 1.16 & 0.907 & \textbf{0.963} & \textbf{1.23} \\
\midrule
\textbf{R1-1.5B} & MATH-500 (500) & 0.847 & 0.958 & 1.45 & 0.758 & \textbf{0.962} & \textbf{2.07} \\
                 & AMC23 (40)    & 0.680 & 0.919 & 1.64 & 0.654 & \textbf{0.942} & \textbf{3.02} \\
                 & GSM8K (1,319)   & 0.800 & 0.939 & 1.92 & 0.703 & \textbf{0.961} & \textbf{2.79} \\
\bottomrule
\end{tabular}
\end{table}

\subsection{Latent Dynamics of Reinforcement Learning}

Here we analyze the effect of reinforcement learning post-training on the evolution of the latent dynamics. To this end, we train Qwen3-4B with GRPO on 2,048 problems from the MATH training split and record checkpoints across training steps. We train with a batch size of 16 problems, a group size of 32, and a constant learning rate of $10^{-6}$. Further details are in Appendix~\ref{app:rl}.

For each of the checkpoints, we continue training the VAE on DeepMath-103K traces as before, and analyze resulting basins on 32 sampled MATH500 problems. 
\begin{table}[htbp] 
\centering
\small
\caption{\textbf{Basins and generation metrics across RL training.}}
\label{tab:rl_basins_metrics}
\begin{tabular}{lccccc}
\toprule
checkpoint & pass@1 & basins & largest basin & \begin{tabular}[c]{@{}c@{}}final states\\ in a basin\end{tabular} & \begin{tabular}[c]{@{}c@{}}median reasoning\\ length\end{tabular} \\
\midrule
 base       & 0.374  & 3.00   & 0.16          & \(55\%\)   &2,632    \\       
step 31  & 0.498 & 2.65 & 0.17 & \(61\%\) & 2,222 \\
step 95  & 0.743 & 2.57 & 0.18 & \(63\%\) & 1,632 \\
step 127 & 0.773 & 2.52 & 0.18 & \(68\%\) & 1,496 \\
\bottomrule
\end{tabular}
\end{table}

We find that over RL steps, an increasing percent of final states end up in a basin, as the accuracy grows. The quantity of basins steadily decreases, indicating the sharpening of the distribution, and fewer local minima, which could explain improved performance, and allow for sharper traversal over the latent space. The model also makes a more efficient search over the latent space, requiring a far lesser median reasoning length over training, indicating that the traversal itself has been optimized.

\clearpage
\section{Conclusion}

By framing a language model's chain-of-thought as a dynamical system on its KV cache and compressing this high-dimensional state via a trained VAE, we demonstrate that standard token-based LLMs implicitly perform continuous latent reasoning, actively steering their trajectories with the model's own vocabulary toward attractor basins. RL training sharpens this landscape directly: as accuracy improves over training, the number of attractor basins steadily decreases and reasoning trajectories shorten, indicating a distribution that is not only more accurate but easier to traverse. Direct latent perturbations extend this picture causally, letting us trade trajectory depth for breadth under a fixed token budget and improve pass@k. 
Taken together, these findings suggest that reasoning in language and latent space are less distinct paradigms than their differing designs imply: ordinary token-based LLMs exhibit some, but not all, of the dynamics associated with energy-based iterative refinement. While their trajectories align with local error descent beyond chance, they do not exhibit slowing down at local minimums. By characterizing both the direction and speed of these dynamics, we take a step toward understanding the underlying computations that drive reasoning in LLMs.



\subsection*{AI use statement}
This paper studies large language models as the primary subject of research. The proposed method trains a KV-cache VAE to compress and analyze the latent reasoning dynamics of frozen, off-the-shelf language models, and performs causal interventions (token injection, latent perturbation) on their reasoning trajectories, as described in the main text. In addition, the authors used large language model tools to assist with non-substantive writing tasks, including improving clarity, editing grammar, drafting checklist responses, and revising explanatory text. All technical ideas, algorithmic design choices, theoretical claims, proofs, experimental results, tables, and conclusions were produced, checked, and approved by the authors. The authors take full responsibility for the content of the paper, including any text that was edited with LLM assistance.




\subsection*{Ethics statement}

This work studies the latent reasoning dynamics of frozen, off-the-shelf Transformer language models using existing pre-training and evaluation datasets. We do not introduce new datasets containing personal or sensitive information, nor do we conduct experiments involving human subjects. The broader ethical considerations of the resulting language models are similar to those of other pretrained language models of comparable scale.



\subsection*{Reproducibility statement}

We provide the architectural specification, model configurations, training budgets, optimization setup, and evaluation protocol needed to reproduce our experiments. Additional implementation and experimental details are provided in the Appendix. We plan to release the code used to train and evaluate the VAE model, along with our model checkpoints.
  


\subsubsection*{Author Contributions}
Prateek Humane led the research and conducted the experiments. He developed the experimental directions in discussion with Supriyo Chakraborty, who provided research guidance, contributed to the interpretation of results, and helped write the paper. Supriyo Chakraborty also led the Nemotron-4B training experiments. Atharv Naphde conducted the reinforcement learning experiments. Irina Rish provided general guidance and feedback on the manuscript. Sabmit Sahu reviewed the manuscript.

\clearpage

\bibliography{iclr2027_conference}
\bibliographystyle{iclr2027_conference}

\appendix

\appendix

\setcounter{topnumber}{3}
\setcounter{bottomnumber}{2}
\setcounter{totalnumber}{5}
\renewcommand{\topfraction}{0.9}
\renewcommand{\bottomfraction}{0.8}
\renewcommand{\textfraction}{0.08}
\renewcommand{\floatpagefraction}{0.75}

\clearpage

\section{KV-cache VAE: full training and evaluation recipe}
\label{app:kv_vae}
\subsection{Training}

This appendix repeats Sections~\ref{sec:vae} and~\ref{sec:vae-validity} with
every detail needed to reproduce the encoder: the frozen models and their
caches, the training corpus, the architecture, the objective with all weights
and schedules, the optimizer and compute, and the validity measurements.
We train one KV-cache VAE per frozen model,
\texttt{DeepSeek-R1-Distill-Qwen-1.5B} (\emph{R1-1.5B}), \texttt{Qwen3-4B} and
\texttt{Nemotron-Nano-4B}; the recipe is shared and each table has one column
per model. 

\paragraph{The state and its dimension.}
The state of Eq.~\ref{eq:state} is the KV cache over the prefix,
$S_t \in \mathbb{R}^{(|q|+t) \times D_{\mathrm{KV}}}$ with
$D_{\mathrm{KV}} = 2\,L\,H_{\mathrm{kv}}\,d_{\mathrm{head}}$ fixed by the frozen
model (Table~\ref{tab:vae_models}). Each position is stored as one flat
\texttt{float16} vector ordered (layer, key/value, KV head, head dimension), so
a $(T, D_{\mathrm{KV}})$ matrix reshapes to
$(T, L, 2, H_{\mathrm{kv}}, d_{\mathrm{head}})$ and back into a per-layer
\texttt{past\_key\_values} cache without a copy. Keys are stored after rotary
position embedding, as the model holds them, and values are raw cache entries;
no standardization is applied at any stage. For a hybrid architecture with
recurrent layers only the attention layers write a cache, and only those are
encoded and modified. Every VAE encodes at most $4096$ positions, prompt
included.

\begin{table}[!htbp]
\centering
\scriptsize
\setlength{\tabcolsep}{0pt}
\caption{\textbf{Frozen models and cache geometry.} $D_{\mathrm{KV}}$ is the
per-token dimension of $S_t$ and the VAE's input width.}
\label{tab:vae_models}
\begin{tabular}{lccc}
\toprule
 & R1-1.5B & Qwen3-4B & Nemotron-Nano-4B \\
\midrule
HF model id & \texttt{DeepSeek-R1-Distill-Qwen-1.5B} & \texttt{Qwen3-4B} & \texttt{Llama-3.1-Nemotron-Nano-4B-v1.1} \\
layers $L$ (encoded) & 28 (all) & 36 (all) & 32 (all) \\
KV heads $H_{\mathrm{kv}}$ & 2 & 8 & 8 \\
head dim $d_{\mathrm{head}}$ & 128 & 128 & 128 \\
$D_{\mathrm{KV}}$ & 14{,}336 & 73{,}728 & 65{,}536 \\
reasoning delimiters & \texttt{<think>} / \texttt{</think>} & \texttt{<think>} / \texttt{</think>} & \texttt{<think>} / \texttt{</think>} \\
positions encoded (cap) & 4096 & 4096 & 4096 \\
frozen-model precision & bf16 & bf16 & bf16 \\
\bottomrule
\end{tabular}%
\end{table}

\paragraph{Training data.}
The VAE trains on KV caches from the frozen model's own generations over a
large math corpus (Table~\ref{tab:vae_data}). The pipeline has four stages.
\textbf{(1)~Generate.} Sample one reasoning trace per problem. The problem
statement is the only user message, wrapped in the model's chat template with
the generation prompt appended; we save prompt${+}$generation token ids and the
indices of the first \texttt{<think>} and last \texttt{</think>} token.
\textbf{(2)~Replay.} Run each trace teacher-forced through the same model and
write its KV cache, truncated to $[0, \texttt{think\_end\_idx})$: the whole
prompt, the \texttt{<think>} token and every reasoning token, exclusive of
\texttt{</think>} itself. Traces that never emit \texttt{</think>} are dropped
here. \textbf{(3)~Shard.} Consolidate into WebDataset tar shards; each sample
carries the $(T, D_{\mathrm{KV}})$ \texttt{float16} KV matrix, the
position-aligned token ids, and \texttt{cot\_len}, \texttt{think\_start\_idx}.
\textbf{(4)~Train.} A fixed block of dataset rows is held out for validation
and model selection; the remaining samples under the $4096$-position cap are
the training data.


\begin{table}[!htbp]
\centering
\scriptsize
\setlength{\tabcolsep}{8pt}
\caption{\textbf{VAE training corpora.} All traces were kept for 4b models while only those that finished within $4096$ tokens were kept for R1-1.5B.}
\label{tab:vae_data}
\begin{tabular}{lccc}
\toprule
 & R1-1.5B & Qwen3-4B & Nemotron-Nano-4B \\
\midrule
source dataset & NuminaMath-CoT & DeepMath & DeepMath \\
HF dataset id & \texttt{AI-MO/NuminaMath-CoT} & \texttt{zwhe99/DeepMath-103K} & \texttt{zwhe99/DeepMath-103K} \\
generation backend & vLLM & vLLM 0.10.2 & vLLM 0.10.2 \\
decoding & greedy ($T{=}0$) & greedy ($T{=}0$) & greedy ($T{=}0$) \\
generation budget (tokens) & 4096 & 4096 & 4096 \\
traces generated & 856{,}763 & 407,368 & 407,368 \\
closed \texttt{</think>} & ${\sim}56\%$ & - & - \\
training samples kept & 483{,}124 & 405,868 & 405,868 \\
validation rows (held out) & first 1{,}500 (1{,}496 traces) & 1{,}500 (1{,}500 traces) & 1{,}500 (1{,}500 traces) \\
length $p_{95}$ & $3254$ & $4095$ & $4093$ \\
\bottomrule
\end{tabular}%
\end{table}

A training example is a (prefix, continuation) pair drawn freshly at each
step. The prefix length is $t \sim \mathcal{U}[t_{\min}, \texttt{cot\_len}]$
with $t_{\min} = \texttt{think\_start\_idx} + 2$, so every prefix contains the
complete prompt, the \texttt{<think>} token and at least one reasoning token.
The continuation is the trace's next $k = \min(M, \texttt{cot\_len} - t)$
tokens, where $M$ is the horizon of Table~\ref{tab:vae_loss}. Prompt KV stays
inside the prefix rather than being masked out; at evaluation the ground-truth
prompt KV is spliced back over $[0, |q|)$ before anything is measured, so no
metric credits or penalizes the model for the prompt. Because every
continuation loss assembles a cache and runs one forward of the frozen model,
which can be batched only when all samples share their prefix and continuation
lengths, we sample one $t$ per batch (the largest feasible common value) and
slice every sample there. Padding is not a substitute: reconstructed keys are
post-RoPE at their own positions, and a continuation rotated from a padded
length would no longer be comparable to the target. Diversity in $t$ arrives
across steps rather than within a batch.

\paragraph{Architecture.}
The encoder and decoder ($\mathrm{Dec}_\psi$) are 6-layer bidirectional
Transformers. The encoder is fed the full KV cache $S_t$ through a linear
projection $D_{\mathrm{KV}} \to d_{\mathrm{model}}$ with fixed sinusoidal
positional encoding. A learned \textsc{cls} token aggregates the prefix, and
linear heads on its output give the posterior
\begin{equation}
  q_\phi(z \mid S_t) = \mathcal{N}\big(\mu_\phi(S_t),\,
  \operatorname{diag}\sigma^2_\phi(S_t)\big),
  \qquad \mu, \log\sigma^2 \in \mathbb{R}^{1024}.
\end{equation}
We take the posterior mean as the latent state, $z_t := \mu_\phi(S_t)$
(Eq.~\ref{eq:zt}), so the coordinate is a deterministic function of the
prefix; the reparameterisation samples only in training mode. The decoder
$\mathrm{Dec}_\psi$ projects one latent to $d_{\mathrm{model}}$, broadcasts it
to all cached positions, adds the same positional encoding, mirrors the encoder
stack and reconstructs a full cache $\hat S_t$ of the same shape as $S_t$
through a linear output layer. Table~\ref{tab:vae_arch} lists every size.
Latent dimensions above $1024$ and a $12/12$-layer stack were tried on
R1-1.5B without better validation performance.

\begin{table}[!htbp]
\centering
\small
\caption{\textbf{KV-VAE architecture.} Only the input width and the resulting
parameter count differ across models.}
\label{tab:vae_arch}
\begin{tabular}{lccc}
\toprule
 & R1-1.5B & Qwen3-4B & Nemotron-Nano-4B \\
\midrule
parameters & 183.7M & 305.4M & 288.6M \\
input width $D_{\mathrm{KV}}$ & 14{,}336 & 73{,}728 & 65{,}536 \\
$d_{\mathrm{model}}$ & \multicolumn{3}{c}{1024} \\
attention heads & \multicolumn{3}{c}{8} \\
FFN width & \multicolumn{3}{c}{4096} \\
encoder / decoder layers & \multicolumn{3}{c}{6 / 6, bidirectional, pre-norm} \\
dropout & \multicolumn{3}{c}{0.1} \\
positional encoding & \multicolumn{3}{c}{fixed sinusoidal, 4096 positions ($+1$ \textsc{cls})} \\
readout & \multicolumn{3}{c}{\textsc{cls} $\to$ linear $\mu$, $\log\sigma^2$} \\
latent dimension $d$ & \multicolumn{3}{c}{1024} \\
VAE precision & \multicolumn{3}{c}{\texttt{float32} (frozen model in its own dtype)} \\
\bottomrule
\end{tabular}%
\end{table}

\paragraph{Training objective.}
The loss is a $\beta$-VAE on the cache plus a continuation term
(Eq.~\ref{eq:loss}),
\begin{equation}
  \mathcal{L}
  = \underbrace{\lVert \hat S_t - S_t \rVert^2}_{\mathcal{L}_{\mathrm{recon}}}
  + \beta\, \underbrace{\mathrm{KL}\big(q_\phi(z \mid S_t)\,\|\,\mathcal{N}(0, I)\big)}_{\mathcal{L}_{\mathrm{KL}}}
  + \mathcal{L}_{\mathrm{cont}},
\end{equation}
where $\hat S_t = \mathrm{Dec}_\psi(z_t)$. Concretely, $\mathcal{L}_{\mathrm{recon}}$
is the mean squared error per position, averaged over the real positions of
the prefix and over the $D_{\mathrm{KV}}$ coordinates, on raw cache values.
The KL is taken per latent dimension, averaged over the batch, floored at a
free-bits threshold $\tau$ and summed over the $d$ dimensions,
\begin{equation}
\mathcal{L}_{\mathrm{KL}}
  = \sum_{j=1}^{d} \max\!\Big(\tau,\;
    \mathbb{E}_{\mathrm{batch}}\big[-\tfrac{1}{2}(1 + \log\sigma_j^2 - \mu_j^2 - \sigma_j^2)\big]\Big),
\end{equation}
which prevents posterior collapse; $\beta$ is annealed linearly from $0$ to
$1$ over the first $30\%$ of the planned steps. The first two terms address
desiderata (i) and (iii). For (ii), the continuation loss has two terms
(Eq.~\ref{eq:cont}),
\begin{equation}
  \mathcal{L}_{\mathrm{cont}} = \gamma_{\mathrm{tf}}\,
    \underbrace{\big\lVert F_\theta(\hat S_t, y_{t+1:t+k}) - S_{t+k} \big\rVert^2}_{\mathcal{L}_{\mathrm{tf}}}
  + \gamma_{\mathrm{gen}}\,
    \underbrace{\big\lVert F_\theta(\hat S_t, \hat y_{t+1:t+k'}) - S_{t+k'} \big\rVert^2}_{\mathcal{L}_{\mathrm{gen}}}
\end{equation}
which differ only in where the continuation tokens come from. Both reshape the
flat reconstruction into a per-layer cache, run the frozen model over the
continuation tokens with it as \texttt{past\_key\_values}, and score the
continuation KV it writes against the true continuation KV, averaged over the
$k$ positions and $D_{\mathrm{KV}}$ coordinates. The teacher-forced term
$\mathcal{L}_{\mathrm{tf}}$ takes the trace's original $k$ tokens
$y_{t+1:t+k}$ in one parallel forward. The generative term
$\mathcal{L}_{\mathrm{gen}}$ supplies only the first continuation token and lets
the model autoregressively generate $k'$ tokens $\hat y_{t+1:t+k'}$ greedily
from $\hat S_t$, made differentiable with a straight-through estimator: with
$p = \mathrm{softmax}(\ell)$ and $h = \mathrm{onehot}(\arg\max \ell)$ the
surrogate $\tilde y = h - \mathrm{sg}(p) + p$ has the one-hot as forward value
and the softmax's gradient, and the next input embedding is $\tilde y E$. This
runs $k'$ sequential frozen-model forwards retained in the autograd graph,
which is what bounds the horizon. Table~\ref{tab:vae_loss} gives every weight.

\begin{table}[!htbp]
\centering
\scriptsize
\setlength{\tabcolsep}{5pt}
\caption{\textbf{Objective hyperparameters.} Symbols as in Eqs.~\ref{eq:loss}
and~\ref{eq:cont}. A single horizon flag $M$ sets both $k$ and $k'$.}
\label{tab:vae_loss}
\begin{tabular}{lccc}
\toprule
 & R1-1.5B & Qwen3-4B & Nemotron-Nano-4B \\
\midrule
reconstruction weight & 1 & 1 & 1 \\
$\beta$ schedule & linear $0 \to 1$, first $30\%$ of steps & linear $0 \to 1$, first $30\%$ of steps & linear $0 \to 1$, first $30\%$ of steps \\
free bits $\tau$ (nats/dim) & 0.5 & 0.5 & 0.5 \\
continuation scored in & KV space & KV space & KV space \\
$\gamma_{\mathrm{tf}}$ & 1.0 & 0.1 & 0.1 \\
$k$ (teacher-forced horizon) & 8 & 32 & 32 \\
$\gamma_{\mathrm{gen}}$ & 0.1 & 0 & 0 \\
$k'$ (generative horizon) & 8 & not used & not used \\
shared prefix length per batch & yes & yes & yes \\
\bottomrule
\end{tabular}%
\end{table}

We tried different variants of the continuation loss before arriving on the
above terms.
\label{app:losses}
They differ in where the mismatch is scored. \emph{(KV-space)} MSE between the
continuation KV produced from the reconstructed prefix and the ground-truth
continuation KV, as above; the tightest signal and the cheapest.
\emph{(Latent-space)} MSE in the encoder's own latent between the encoding of
[true prefix $\Vert$ true continuation KV] and of [true prefix $\Vert$ predicted
continuation KV]; the encoder is frozen for this term so the distance is a fixed
yardstick that cannot be shortened by collapsing the metric.
\emph{(Token-space)} cross-entropy of the frozen model's next-token
distributions under the reconstructed prefix against the true continuation
tokens, which never sees the continuation KV. Each can be combined with
teacher-forced or generated continuation tokens.


\begin{table}[!htbp]
\centering
\footnotesize
\setlength{\tabcolsep}{2pt}
\caption{\textbf{Optimizer and run length.} ``Planned'' steps correspond to
the configured epoch budget; runs were stopped by allocation and the
best-validation checkpoint is used.}
\label{tab:vae_optim}
\begin{tabular}{lccc}
\toprule
 & R1-1.5B & Qwen3-4B & Nemotron-Nano-4B \\
\midrule
optimizer & AdamW & AdamW & AdamW \\
learning rate & $10^{-4}$ & $10^{-4}$ & $10^{-4}$ \\
weight decay & $10^{-2}$ & $10^{-2}$ & $10^{-2}$ \\
gradient clipping (norm) & 1.0 & 1.0 & 1.0 \\
LR schedule & cosine to $0.1\times$ & cosine to $0.1\times$ & cosine to $0.1\times$ \\
batch size per rank & 4 & 4 ($\times 8$ accumulation) & 4 ($\times 8$ accumulation) \\
GPUs (DDP ranks) & 64 (8 nodes $\times$ 8 GCDs) & 8 (8$\times$H100) & 8 (8$\times$H100) \\
effective batch & 256 & 128 & 128 \\
steps completed (epochs) & 19{,}800 (10.5) & 3,915(5) & 3,132 (4) \\
selected checkpoint & step 16{,}983 (epoch 9) & step 3,915 (epoch 5) & step 3,132 (epoch 4) \\
\bottomrule
\end{tabular}%
\end{table}

\subsection{VAE validity}
\label{app:vae-validity}
We use $z_t$ as a shared coordinate for the full prefix state. Before analyzing
dynamics in the VAE's coordinate system, we confirm the trained VAE performance
against baselines. We refer to a resampled baseline where tokens $y'$ are
resampled in place of the trace's original tokens, so that
$S'_t = F_\theta(S_0, y'_{1:t})$ is an independent trace of the same problem
and $S'_{t+k} = F_\theta(S_t, y'_{t+1:t+k})$ is a resampled continuation of the
same prefix. All measurements use traces held out from VAE training, at
sampling temperature $0.6$, and are reported per model in
Table~\ref{tab:vae_validity}.

\paragraph{Reconstruction.}
The decoded cache should be closer to its source than a different trace of
the same problem is at the same depth,
$\lVert \hat S_t - S_t \rVert \ll \lVert S'_t - S_t \rVert$. We report the
relative error $\lVert \hat S_t - S_t\rVert/\lVert S_t\rVert$ at fixed depths
$t$ from $128$ to $4096$; on R1-1.5B it is $0.08$ and flat from $t{=}128$ to
$3072$ even though the training traces are short (Table~\ref{tab:vae_data}),
so the deep rows of the landscapes measure dynamics, not encoder failure.

\paragraph{Continuation.}
Running the frozen model from the reconstructed cache $\hat S_t$ on the trace's
original next $k$ tokens should land closer to the true continuation than
resampling $k$ different tokens from the true cache $S_t$,
$\lVert F_\theta(\hat S_t, y_{t+1:t+k}) - S_{t+k} \rVert \ll
 \lVert F_\theta(S_t, y'_{t+1:t+k}) - S_{t+k} \rVert$.
We score the same comparison in KV space and in token space as the per-token
KL between the next-token distributions under $\hat S_t$ and under $S_t$.

\paragraph{Continuation accuracy.}
Generating from the decoded cache should solve the problem about as often as
generating from the true one,
$P_\theta(\mathrm{correct} \mid F_\theta(\hat S_t, y_{t:T})) \approx
 P_\theta(\mathrm{correct} \mid S_T)$, measured from decoded prefixes at
$t = 25\%, 50\%, 75\%$ of a trace. The reconstructed cache reproduces the
original trace's exact \emph{specific} answer only at a similar rate to a
resample, so all observational results use the encoder alone and the
interventions of Section~\ref{sec:interventions} add
$\mathrm{Dec}(z+\delta v) - \mathrm{Dec}(z)$ to the true cache instead of
replacing it.

\paragraph{Closure.}
The dynamics on $z$ are not closed by construction, since $z_{t+1}$ is a fresh encoding of $S_{t+1}$ and not a function of $z_t$. To test Markovianness, we take two states $S_a, S_b$ from different traces of one problem with $\lVert z_a - z_b\rVert \le r$ . Then generate $o$ additional tokens from each state and measure the separation of the encoded results,
$D(o) = \lVert \mathrm{Enc}_\phi(F_\theta(S_a, y^a_{1:o}))
      - \mathrm{Enc}_\phi(F_\theta(S_b, y^b_{1:o}))\rVert$.
Two references bound it: the floor $D_{\mathrm{floor}}(o)$, two resamples of
one identical prefix, which is the separation sampling noise alone produces,
and the ceiling $D_{\mathrm{ceil}}(o)$, two unrelated states at matched
depth. The closure residual
\begin{equation}
  \rho(o) = \frac{D(o) - D_{\mathrm{floor}}(o)}{D_{\mathrm{ceil}}(o) - D_{\mathrm{floor}}(o)}
\end{equation}
is $0$ if $z$ is a state and $1$ if it carries no information about the
future. At $o = 512$ we find $\rho = 0.20$ $[0.17, 0.22]$ over $478$ pairs,
unchanged across sampling temperatures $0.6$, $1.0$ and $1.5$, and monotone
in the initial separation: $0.83$ $[0.75, 0.92]$ for pairs $3.3$ apart down
to $0.14$ $[0.06, 0.24]$ for pairs $0.8$ apart. Nearby in $z$ means nearly the same future, up to sampling noise, and we treat $z$ as an approximate
state on that basis.


  \begin{table}[!htbp]
  \centering
  \footnotesize
  \setlength{\tabcolsep}{3pt}
  \caption{\textbf{VAE validity per model.} Reconstruction is the relative error
  $\lVert\hat S_t - S_t\rVert/\lVert S_t\rVert$ at the listed reasoning depths,
  with the mean over depths in its own column. KL and continuation accuracy are
  reported at $t=25/50/75\%$. Brackets are $95\%$ bootstrap intervals.}
  \label{tab:vae_validity}
  \begin{tabular}{lccc}
  \toprule
  Model & reconstruction depths & reconstruction error & mean \\
  \midrule
  R1-1.5B & $64/256/1024/2048$ & $0.073/0.075/0.077/0.080$ & $0.076$ \\
  Qwen3-4B & $64/256/1024/2048$ & $0.561/0.555/0.545/0.540$ & $0.550$ \\
  Nemotron-Nano-4B & $64/256/1024/2048$ & $0.469/0.524/0.546/0.547$ & $0.520$ \\
  \bottomrule
  \end{tabular}%
  \par\smallskip
  \begin{tabular}{lccc}
  \toprule
   & R1-1.5B & Qwen3-4B & Nemotron-Nano-4B \\
  \midrule
  per-token KL (nats), $t=25/50/75\%$ & $0.30/0.53/0.95$ & $0.12/0.20/0.22$ & $0.25/0.43/0.63$ \\
  continuation accuracy from $\hat S_t$, $t=25/50/75\%$ & $0.60/0.58/0.56$ & $0.80/0.76/0.56$ & $0.83/0.63/0.37$ \\
  accuracy from the true prefix & $0.64$ & $0.94$ & $0.96$ \\
  closure $\rho(512)$ & $0.20\;[0.17,0.22]$ & $0.42\;[0.38,0.46]$ & $0.43\;[0.38,0.47]$ \\
  \bottomrule
  \end{tabular}%
  \end{table}

\section{Analysis Setup}
\label{app:analysis_details}


\paragraph{DeepSeek-R1-Distill-Qwen-1.5B}
Our primary analysis uses temperature $T=0.6$. We perform analyses on MATH-500, GPQA platinum \citep{rein2023gpqagraduatelevelgoogleproofqa}, and StateBench (aperiodic, peoples in rooms subset \cite{petty2026finegrainedhierarchybenchmarkstate}).
We sample 32 questions from each benchmark for this analysis, resampling any questions where the model solves that question without any reasoning, or questions where no model rollouts ever solve the problem (as both of these error fields are perfectly flat). Although both StateBench and GPQA are not math benchmarks, we reuse the same KV-VAE trained on math data, and our same results generally hold, indicating that our analysis and VAE encode true reasoning information as opposed to math specific results.

The error field is evaluated by forcing answers 16 times at 28 reasoning depths with a 1{,}024-token answer budget and strict boxed-answer grading. We use 128 traces per problem. For gradient estimation, we construct per-problem PCA bases. For latent interventions, we use the top eight global principal components calculated from held out Numina traces.

\paragraph{Qwen3-4B and Nemotron-Nano-4B.}
\label{app:repro_qwen}
We apply the same pipeline to \texttt{Qwen/Qwen3-4b} and \texttt{nvidia/Llama-3.1-Nemotron-Nano-4B-v1.1}, with its own VAE and its own
probed field.
Unless specified otherwise, the analysis use the same setting as described above for DeepSeek-R1-Distill-Qwen-1.5B. The error field is probed every 32 tokens with 8 forced-close answers. 

\section{Causal intervention algorithms and results}
\subsection{Latent Seeds}

We run the latent seed algorithm presented in the main paper against 11 other settings grouped into 4 general approaches to improving pass@k performance: token sampling, prompt diversity, trajectory branching, and representation perturbation. 

  \paragraph{Token sampling.} One method to promote answer diversity is to change the way tokens are sampled along a trace. 
  \emph{Temperature} raises $T$ to $0.8$ or $1.0$.
  \emph{min-$p$}~\citep{nguyen2025turningheatminpsampling} samples at $T{=}1.0$ and discards tokens whose probability is below $0.1$ times that of the most likely token.
  \emph{Early-hot} samples the first 32 tokens at $T{=}1.2$ (no top-$p$) and the rest with the reference sampler, so traces diverge early but reason normally afterwards.
  \emph{Arithmetic sampling}~\citep{vilnis2023arithmeticsamplingparalleldiverse} gives the 8 traces evenly spaced codes $c_i=(u+i/9)\bmod 1$ with a shared uniform offset $u$, and decodes each trace by inverting the reference sampler's CDF with its code. Each trace is marginally an exact $T{=}0.6$ sample, so any gain comes from coordinating the 8 traces alone.

  \paragraph{Prompt diversity.} These methods change the prompt directly.
  \emph{DivSampling}~\citep{wang2026effectsamplingdiversityscaling} appends a different general problem-solving directive to each trace's prompt (e.g., work backwards from what is being asked'' or try small cases to find a pattern'').
  \emph{Sequential ``different answer''} generates the 8 traces in turn: trace $k$ is shown the distinct answers of traces $1,\dots,k{-}1$ and asked to solve the problem again from scratch with a different approach.
  \paragraph{Trajectory branching.} These methods fork traces from a shared start.
  \emph{CoT-decoding}~\citep{wang2024chainofthoughtreasoningprompting} starts each trace's reasoning with a different one of the 8 most probable first tokens after \texttt{<think>}, then continues with the greedy decoding.
  \emph{Prefix branching} samples 4 prefixes of 256 tokens and continues each one twice.
  
  \paragraph{Representation perturbation.} These methods perturb the model's input or
  internal state rather than its tokens.
  \emph{Random soft prompt}~\citep{kim2026noisediversityrandomembedding} inserts 4 random embedding vectors after the question, drawn fresh for each trace from a Gaussian whose per-element standard deviation matches the embedding table.
  \emph{Latent seeds} encode the KV cache at the start of reasoning, move the latent by $\delta{=}8$ along one of 8 mutually orthogonal directions (one per trace) drawn inside the top-8 principal components of the latent space, decode the perturbed cache, and continue with the reference sampler. We calculate the top 8-PCA dimensions (as well as our initial choice of $\delta=8$) from a held out sample of 32 questions from the numina dataset. 

\paragraph{Results.}
We find that our latent perturbation strategy performed better than most of the existing technique in terms of pass@8 scores. We believe working at the latent level provided our strategy an advantage over the existing sampling techniques. 
Our experiments spanned 3 different tasks (MATH500, GSM8k, AMC23), and three different models (DeepSeek-R1-1.5B, Qwen3-4B, Nemotron-4B). 

  \begin{table*}[ht]
  \centering
  \small
  \setlength{\tabcolsep}{4pt}
  \caption{\textbf{Comparison of inference time diversity methods on DeepSeek-R1-Distill-Qwen-1.5B, MATH-500, GSM8K, AMC23.} Every method draws $B{=}8$ traces per question with a $16{,}384$-token budget; methods that do not set their own sampler
  use $T{=}0.6$, top-$p{=}0.95$ default settings. $^\dagger$AMC23 sampled 32 traces per problem rather than 8 to give better estimates given the small number of questions in the dataset.}
  \label{tab:baselines_full}
  \resizebox{1.03\textwidth}{!}{
  \begin{tabular}{l ccc ccc ccc}
  \toprule
   & \multicolumn{3}{c}{\textbf{MATH-500 (500)}} & \multicolumn{3}{c}{\textbf{GSM8K (1{,}319)}} & \multicolumn{3}{c}{\textbf{AMC23 (40)$^{\dagger}$}} \\
  \cmidrule(lr){2-4} \cmidrule(lr){5-7} \cmidrule(lr){8-10}
  \textbf{Method} & pass@1 & pass@8 & distinct & pass@1 & pass@8 & distinct & pass@1 & pass@8 & distinct \\
  \midrule
  \multicolumn{10}{l}{\textit{Token sampling}} \\
  Temperature $T{=}0.6$ (baseline) & 0.847 & 0.958 & 1.45 & 0.800 & 0.939 & 1.92 & 0.680 & 0.919 & 1.64 \\
  Temperature $T{=}0.8$ & 0.847 & 0.958 & 1.53 & 0.800 & 0.951 & 2.02 & 0.684 & 0.931 & 1.86 \\
  Temperature $T{=}1.0$ & 0.848 & 0.952 & 1.54 & 0.793 & 0.948 & 2.09 & 0.699 & 0.931 & 1.85 \\
  min-$p$ ($T{=}1.0$, $p_{\min}{=}0.1$) & \textbf{0.850} & 0.960 & 1.54 & 0.800 & 0.953 & 2.03 & \textbf{0.706} & 0.925 & 1.73 \\
  Early-hot schedule & 0.840 & 0.950 & 1.49 & 0.794 & 0.951 & 2.05 & 0.682 & 0.925 & 1.65 \\
  Arithmetic sampling & 0.845 & \textbf{0.962} & 1.46 & 0.802 & 0.941 & 1.90 & 0.675 & 0.906 & 1.69 \\
  \midrule
  \multicolumn{10}{l}{\textit{Prompt diversity}} \\
  DivSampling & 0.826 & 0.946 & 1.56 & 0.791 & 0.955 & 2.08 & 0.667 & 0.912 & 1.79 \\
  Sequential ``different answer'' & 0.830 & 0.956 & 1.40 & \textbf{0.817} & 0.945 & 1.59 & 0.677 & 0.900 & 1.62 \\
  \midrule
  \multicolumn{10}{l}{\textit{Trajectory branching}} \\
  CoT-decoding (top-8 first tokens) & 0.797 & 0.944 & 1.95 & 0.808 & 0.958 & 1.97 & 0.623 & 0.906 & 2.25 \\
  Prefix branching ($4{\times}2$) & 0.836 & 0.956 & 1.47 & 0.806 & 0.940 & 1.72 & 0.681 & 0.938 & 1.71 \\
  \midrule
  \multicolumn{10}{l}{\textit{Representation perturbation}} \\
  Random soft prompt & 0.818 & 0.948 & 1.63 & 0.763 & 0.946 & 2.28 & 0.672 & 0.919 & 1.77 \\
  \textbf{Latent seeds} ($\delta{=}8$) & 0.758 & \textbf{0.962} & \textbf{2.07} & 0.703 & \textbf{0.961} & \textbf{2.79} & 0.654 & \textbf{0.942} & \textbf{3.02 }\\
  \bottomrule
  \end{tabular}
  }
  \end{table*}

  \begin{table*}[ht]
  \centering
  \small
  \setlength{\tabcolsep}{4pt}
  \caption{\textbf{Comparison of inference time diversity methods on Qwen3-4B, MATH-500, GSM8K, AMC23.} Every method draws $B{=}8$ traces per question with a $16{,}384$-token budget; methods that do not set their own sampler use
  $T{=}0.6$, top-$p{=}0.95$ default settings. Each method samples 32 traces per problem (4 sets of 8; $T{=}0.6$ uses the unbiased pass@8 estimate over the 32) to give better estimates given the small number of questions.}
  \label{tab:baselines_qwen3}
  \resizebox{1.03\textwidth}{!}{
  \begin{tabular}{l ccc ccc ccc}
  \toprule
   & \multicolumn{3}{c}{\textbf{MATH-500 (32)}} & \multicolumn{3}{c}{\textbf{GSM8K (100)}} & \multicolumn{3}{c}{\textbf{AMC23 (40)}} \\
  \cmidrule(lr){2-4} \cmidrule(lr){5-7} \cmidrule(lr){8-10}
  \textbf{Method} & pass@1 & pass@8 & distinct & pass@1 & pass@8 & distinct & pass@1 & pass@8 & distinct \\
  \midrule
  \multicolumn{10}{l}{\textit{Token sampling}} \\
  Temperature $T{=}0.6$ (baseline) & 0.876 & 0.921 & 1.15 & 0.939 & 0.958 & 1.09 & 0.887 & 0.981 & 1.09 \\
  Temperature $T{=}0.8$ & \textbf{0.882} & 0.930 & 1.16 & 0.939 & 0.958 & 1.10 & 0.889 & \textbf{0.994} & 1.15 \\
  Temperature $T{=}1.0$ & 0.881 & 0.938 & 1.17 & 0.938 & 0.960 & 1.10 & 0.889 & 0.981 & 1.06 \\
  min-$p$ ($T{=}1.0$, $p_{\min}{=}0.1$) & 0.877 & 0.938 & 1.25 & 0.937 & 0.955 & 1.11 & \textbf{0.894} & 0.981 & 1.09 \\
  Early-hot schedule & 0.875 & 0.945 & 1.20 & \textbf{0.941} & 0.955 & 1.08 & 0.879 & \textbf{0.994} & 1.14 \\
  Arithmetic sampling & 0.881 & 0.945 & 1.24 & 0.938 & 0.955 & 1.09 & 0.881 & 0.988 & 1.13 \\
  \midrule
  \multicolumn{10}{l}{\textit{Prompt diversity}} \\
  DivSampling & 0.870 & 0.945 & 1.25 & 0.935 & 0.955 & 1.11 & 0.878 & 0.988 & 1.12 \\
  Sequential ``different answer'' & 0.877 & 0.930 & 1.12 & 0.935 & 0.955 & 1.07 & 0.892 & 0.988 & 1.08 \\
  \midrule
  \multicolumn{10}{l}{\textit{Trajectory branching}} \\
  CoT-decoding (top-8 first tokens) & 0.859 & 0.945 & 1.20 & 0.936 & 0.953 & 1.12 & 0.880 & 0.981 & 1.16 \\
  Prefix branching ($4{\times}2$) & 0.881 & 0.945 & 1.16 & 0.939 & 0.950 & 1.08 & 0.880 & 0.988 & 1.11 \\
  \midrule
  \multicolumn{10}{l}{\textit{Representation perturbation}} \\
  Random soft prompt & 0.858 & 0.922 & \textbf{1.44} & 0.938 & 0.958 & \textbf{1.39} & 0.859 & 0.975 & \textbf{1.49} \\
  \textbf{Latent seeds} ($\delta{=}8$) & 0.837 & \textbf{0.953} & 1.42 & 0.919 & \textbf{0.965} & 1.17 & 0.830 & 0.969 & 1.32 \\
  \bottomrule
  \end{tabular}
  }
  \end{table*}

  \begin{table*}[ht]
  \centering
  \small
  \setlength{\tabcolsep}{4pt}
  \caption{\textbf{Comparison of inference time diversity methods on Llama-3.1-Nemotron-Nano-4B, MATH-500, GSM8K, AMC23.} Every method draws $B{=}8$ traces per question with a $16{,}384$-token budget; methods that do not set their
  own sampler use $T{=}0.6$, top-$p{=}0.95$ default settings. Each method samples 32 traces per problem (4 sets of 8; $T{=}0.6$ uses the unbiased pass@8 estimate over the 32) to give better estimates given the small number of
  questions.}
  \label{tab:baselines_nemotron}
  \resizebox{1.03\textwidth}{!}{
  \begin{tabular}{l ccc ccc ccc}
  \toprule
   & \multicolumn{3}{c}{\textbf{MATH-500 (32)}} & \multicolumn{3}{c}{\textbf{GSM8K (100)}} & \multicolumn{3}{c}{\textbf{AMC23 (40)}} \\
  \cmidrule(lr){2-4} \cmidrule(lr){5-7} \cmidrule(lr){8-10}
  \textbf{Method} & pass@1 & pass@8 & distinct & pass@1 & pass@8 & distinct & pass@1 & pass@8 & distinct \\
  \midrule
  \multicolumn{10}{l}{\textit{Token sampling}} \\
  Temperature $T{=}0.6$ (baseline) & 0.814 & 0.878 & 1.09 & 0.913 & 0.956 & 1.16 & 0.807 & 0.937 & 1.00 \\
  Temperature $T{=}0.8$ & 0.821 & 0.883 & 1.09 & \textbf{0.916} & 0.948 & 1.15 & 0.813 & 0.938 & 1.05 \\
  Temperature $T{=}1.0$ & 0.808 & 0.875 & 1.09 & 0.910 & 0.950 & 1.16 & 0.810 & 0.938 & 1.04 \\
  min-$p$ ($T{=}1.0$, $p_{\min}{=}0.1$) & 0.824 & 0.898 & 1.07 & 0.912 & 0.948 & 1.17 & 0.818 & 0.944 & 0.99 \\
  Early-hot schedule & 0.812 & 0.891 & 1.05 & 0.913 & 0.953 & 1.17 & 0.805 & 0.944 & 1.04 \\
  Arithmetic sampling & 0.817 & 0.906 & 1.06 & 0.914 & 0.953 & 1.18 & 0.797 & \textbf{0.950} & 1.07 \\
  \midrule
  \multicolumn{10}{l}{\textit{Prompt diversity}} \\
  DivSampling & 0.816 & 0.898 & 1.12 & 0.910 & 0.955 & 1.22 & 0.798 & 0.944 & 1.06 \\
  Sequential ``different answer'' & 0.710 & 0.883 & 1.03 & 0.782 & 0.943 & 1.13 & 0.742 & 0.944 & 1.09 \\
  \midrule
  \multicolumn{10}{l}{\textit{Trajectory branching}} \\
  CoT-decoding (top-8 first tokens) & 0.814 & 0.914 & 1.05 & 0.915 & 0.950 & 1.16 & 0.787 & 0.938 & 1.11 \\
  Prefix branching ($4{\times}2$) & 0.829 & 0.914 & 1.02 & 0.914 & 0.948 & 1.16 & 0.796 & \textbf{0.950} & 1.07 \\
  \midrule
  \multicolumn{10}{l}{\textit{Representation perturbation}} \\
  Random soft prompt & 0.812 & 0.898 & 1.04 & 0.905 & 0.950 & 1.22 & 0.777 & \textbf{0.950} & 1.07 \\
  \textbf{Latent seeds} ($\delta{=}8$) & \textbf{0.832} & \textbf{0.938} & \textbf{1.19} & 0.907 & \textbf{0.963} & \textbf{1.23} & 0.705 & 0.931 & \textbf{1.28} 
   \\
  \bottomrule
  \end{tabular}
  }
  \end{table*}

\begin{table}[!htbp]
\centering
\caption{\textbf{Latent restart delta sweep on DeepSeek-R1-Distill-Qwen-1.5B.} Latent restart vs.\ temperature sampling at $B = 8$, 32 random MATH-500 problems. ``distinct'' is the number of distinct answers among the eight restarts.}
\label{tab:steer}
\begin{tabular}{lccccc}
\toprule
arm & pass@$8$ & distinct & mean & majority & tokens \\
\midrule
$\tau = 0.6$                & 0.733 & 2.13 & \textbf{0.636} & 0.685 & \textbf{45.8k} \\
$\tau = 1.0$                & 0.718 & 2.32 & 0.605 & 0.666 & 48.2k \\
$\delta = 0$ (control)       & 0.719 & 2.06 & 0.629 & \textbf{0.688} & 70.5k \\
$\delta = 4$                & 0.750 & 2.38 & 0.602 & 0.656 & 75.0k \\
$\delta = 8$                & \textbf{0.812} & 3.00 & 0.535 & \textbf{0.688} & 88.1k \\
$\delta = 16$               & 0.750 & \textbf{4.12} & 0.375 & 0.531 & 102.6k \\
\bottomrule
\end{tabular}
\end{table}

\clearpage
\section{Direction: the policy sets the direction of the flow}
\label{app:direction}

\paragraph{Gradient alignment nulls.}
We test alignments against two nulls built from the same latent steps. \emph{Random directions:} each step is scored against a uniformly random direction in the same 32-PC subspace. \emph{Shuffled error labels:} within each problem we randomly shuffle the error labels in the field $E$ and refit the local gradient with the identical estimator (20 permutations). This removes any relation between the error field and the latent geometry while keeping the estimator, the probed states and the step distribution fixed. We average alignment within each trace and then over traces, and report 95\% confidence intervals over problems, and test for alignment above the shuffled-label null with a one-sided $t$-test on per-problem means. We report effect size with Cohen's $d$: the excess over the shuffled-label null divided by the pooled per-step standard deviation of observed and null alignments. To compare arms we also report each arm's alignment as a percentage of the unperturbed control from the same prefixes. The control is aligned with the gradient field above chance, and during the perturbation window, off policy tokens fall to chance or worse (See table \ref{tab:direction_during}). Table~\ref{tab:direction_after} shows that there is a systematic bias to follow the error direction across all arms after the perturbation window ends.

\paragraph{Separating depth from the gradient.}
The error $E$ falls with depth, and every step adds tokens, so a positive alignment $a_t$ could arise
  simply because the state moves forward in depth, even if the step direction ignored the error
  landscape. To separate the two, we split the descent direction into the part that points along depth
  and the remainder. At the midpoint $x_t$ of a step, let
  \[
    g_t = \frac{-\nabla\hat E(x_t)}{\lVert\nabla\hat E(x_t)\rVert}, \qquad
    d_t = \frac{\nabla\hat\tau(x_t)}{\lVert\nabla\hat\tau(x_t)\rVert},
  \]
  where $\nabla\hat\tau$ is the local depth gradient: the slope of Eq.~\eqref{eq:localgrad} with each
  label $E_j$ replaced by the depth $\tau_j$ of state $z_j$ (same kernel, bandwidth and held-out trace as
  $\nabla\hat E$). With $c_t = g_t\!\cdot d_t$ and $r_t$ the unit vector along $g_t - c_t d_t$, which is
  orthogonal to $d_t$,
  \[
    g_t = c_t\, d_t + \sqrt{1-c_t^2}\; r_t ,
  \]
  and the alignment of Eq.~\eqref{eq:align} splits exactly into two terms,
  \begin{equation}
    a_t = \langle u_t, g_t \rangle =
    \underbrace{c_t \langle u_t, d_t \rangle}_{\text{depth part}}
    +
    \underbrace{\sqrt{1-c_t^2}\,\langle u_t, r_t \rangle}_{\text{beyond-depth part}}.
    \label{eq:split}
   \end{equation}
 The depth part is non-zero only if the step moves along the depth direction and the error gradient
  points along it; if $E$ depended on the state only through depth, then $g_t = d_t$ and the
  beyond-depth part would vanish. The beyond-depth part measures how much the step follows the
  component of the error gradient that depth cannot account for. The split assigns to depth every
  component of $g_t$ that is collinear with $d_t$, including genuine progress that happens to coincide
  with depth, so the beyond-depth part is a conservative estimate. Both parts are aggregated like
  $a_t$ (per-trace means, 95\% CIs by bootstrap over problems). Replacing $d_t$ by a single
  global depth direction per problem (a ridge readout of depth from $z$) gives the same conclusions.
  
\begin{figure}[ht]
    \centering
    \includegraphics[width=0.5\linewidth]{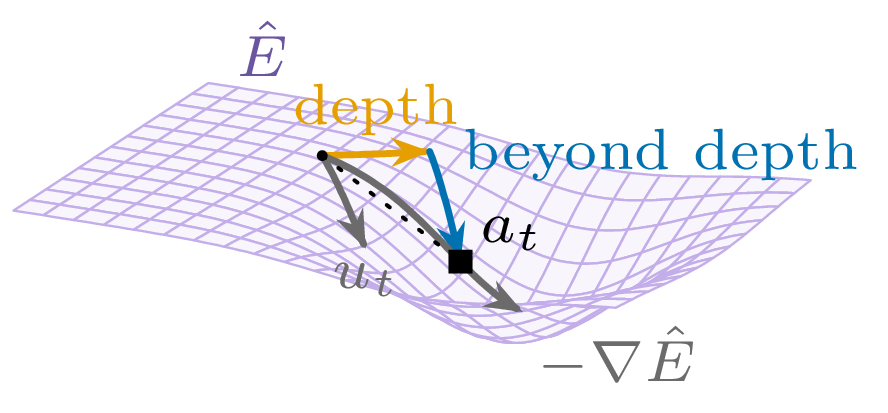}
    \caption{Visualization of separating depth from the gradient.}
    \label{fig:depth_picto}
\end{figure}


\begin{table}
    \centering
    \small
    \resizebox{1.07\textwidth}{!}{
    \begin{tabular}{llcccc}
    \toprule
    Model & Dataset & $a_t$ & depth part & beyond-depth part & beyond-depth share \\
    \midrule
    R1-1.5B     & MATH-500     & $+0.0262 \pm 0.0099$ & $+0.0129 \pm 0.0103$ & $+0.0134 \pm 0.0054$ & $51 \pm 27\%$ \\
    R1-1.5B     & GPQA-Diamond & $+0.0217 \pm 0.0098$ & $+0.0109 \pm 0.0099$ & $+0.0108 \pm 0.0088$ & $50 \pm 39\%$ \\
    R1-1.5B     & StateBench   & $+0.0131 \pm 0.0041$ & $+0.0051 \pm 0.0041$ & $+0.0081 \pm 0.0055$ & $61 \pm 33\%$ \\
    Qwen3-4B    & MATH-500     & $+0.0072 \pm 0.0022$ & $+0.0039 \pm 0.0023$ & $+0.0033 \pm 0.0033$ & $46 \pm 36\%$ \\
    Nemotron-4B & MATH-500     & $+0.0104 \pm 0.0014$ & $+0.0017 \pm 0.0014$ & $+0.0087 \pm 0.0016$ & $84 \pm 13\%$ \\
    \bottomrule
    \end{tabular}
    }
   \caption{Mean alignment $a_t$ of the steps of unperturbed reasoning traces, split into its depth and beyond-depth parts (Eq.~\eqref{eq:split}). The beyond-depth part is positive in every dataset and is a lower bound on the non-depth share, since the split assigns to depth everything collinear with it.}   
    \label{tab:depth_share}
\end{table}

\begin{figure}[p]
\centering
\includegraphics[width=\textwidth]{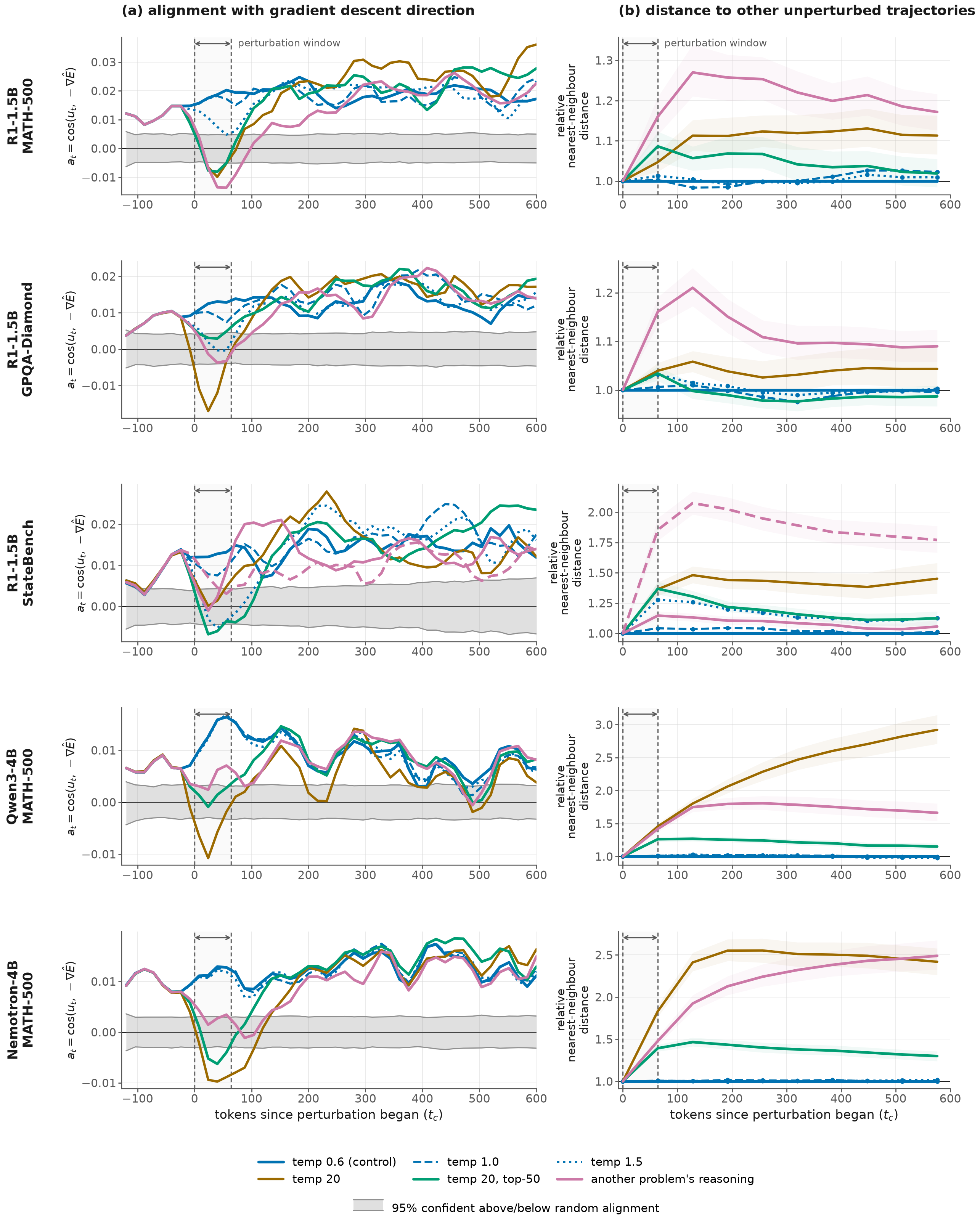}
 \caption{\textbf{Token injection across models and tasks.} \textbf{(a)} Alignment $a_t$ of each latent step with $-\nabla\hat{E}$. Grey shows the 95th percentile of the same control aligned with random directions in the 32-PC subspace (1000 draws); curves above (or below) it are aligned (or anti-aligned) with $-\nabla\hat{E}$ more than chance. \textbf{(b)} Distance to the nearest unperturbed trajectories at matched depth, relative to the matched control (Eq.~\ref{eq:cloud}). For StateBench, different problem instances reuse the same vocabulary of proper nouns and logical terms, resulting in substantial structural overlap between reasoning traces. This makes the injected trajectories appear more similar to the temperature-20, top-50 control than in other tasks. For reference of a real different problem, we therefore include a \emph{dashed pink} line showing the effect of injecting MATH-500 reasoning tokens indicating an irreversibly corrupted reasoning state.}

\label{fig:grad_align_overview}
\end{figure}

\begin{table}[p]
\centering
\small
\setlength{\tabcolsep}{5pt}
\renewcommand{\arraystretch}{1.1}

\begin{tabular}{lrrrr}
\toprule
Perturbation type & $a_t$ [95\% CI] & Cohen's $d$ & \% of Control [95\% CI] & $p$-value \\
\midrule

\multicolumn{5}{l}{\textbf{R1-1.5B -- MATH-500}} \\
\midrule
Temp 0.6 (control) & +0.021 [\textbf{+0.011}, +0.032] & 0.23 & 100 & $2.0 \times 10^{-3}$ \\
Temp 1.0 & +0.022 [\textbf{+0.011}, +0.033] & 0.24 & 104 [88, 122] & $2.0 \times 10^{-3}$ \\
Temp 1.5 & +0.022 [\textbf{+0.011}, +0.033] & 0.24 & 104 [91, 120] & $3.0 \times 10^{-3}$ \\
Temp 20, top-50 & +0.022 [\textbf{+0.012}, +0.035] & 0.25 & 108 [93, 123] & $3.0 \times 10^{-3}$ \\
Another problem's reasoning & +0.019 [\textbf{+0.010}, +0.030] & 0.21 & 93 [79, 108] & $4.0 \times 10^{-3}$ \\
Temp 20 & +0.025 [\textbf{+0.014}, +0.036] & 0.27 & 122 [99, 165] & $1.0 \times 10^{-3}$ \\

\midrule
\multicolumn{5}{l}{\textbf{R1-1.5B -- GPQA-Diamond}} \\
\midrule
Temp 0.6 (control) & +0.015 [\textbf{+0.007}, +0.022] & 0.18 & 100 & $1.0 \times 10^{-3}$ \\
Temp 1.0 & +0.016 [\textbf{+0.008}, +0.025] & 0.20 & 111 [97, 133] & $1.0 \times 10^{-3}$ \\
Temp 1.5 & +0.016 [\textbf{+0.007}, +0.026] & 0.20 & 111 [94, 127] & $2.0 \times 10^{-3}$ \\
Temp 20, top-50 & +0.018 [\textbf{+0.010}, +0.027] & 0.22 & 120 [105, 149] & $6.8 \times 10^{-4}$ \\
Another problem's reasoning & +0.015 [\textbf{+0.005}, +0.025] & 0.18 & 103 [73, 122] & $5.0 \times 10^{-3}$ \\
Temp 20 & +0.018 [\textbf{+0.010}, +0.027] & 0.22 & 125 [107, 157] & $5.8 \times 10^{-4}$ \\

\midrule
\multicolumn{5}{l}{\textbf{R1-1.5B -- StateBench}} \\
\midrule
Temp 0.6 (control) & +0.014 [\textbf{+0.006}, +0.022] & 0.19 & 100 & $2.0 \times 10^{-3}$ \\
Temp 1.0 & +0.016 [\textbf{+0.009}, +0.023] & 0.22 & 110 [96, 142] & $4.4 \times 10^{-4}$ \\
Temp 1.5 & +0.014 [\textbf{+0.007}, +0.021] & 0.18 & 97 [84, 121] & $1.0 \times 10^{-3}$ \\
Temp 20, top-50 & +0.013 [\textbf{+0.007}, +0.018] & 0.17 & 89 [69, 128] & $4.6 \times 10^{-4}$ \\
Another problem's reasoning & +0.016 [\textbf{+0.008}, +0.023] & 0.20 & 112 [80, 171] & $1.0 \times 10^{-3}$ \\
Temp 20 $^\dagger$& +0.012 [+0.000, +0.023] & 0.14 & 82 [-8, 135] & $3.2 \times 10^{-2}$ \\

\midrule
\multicolumn{5}{l}{\textbf{Qwen3-4B -- MATH-500}} \\
\midrule
Temp 0.6 (control) & +0.010 [\textbf{+0.007}, +0.013] & 0.14 & 100 & $3.0 \times 10^{-7}$ \\
Temp 1.0 & +0.010 [\textbf{+0.007}, +0.013] & 0.14 & 98 [93, 103] & $3.4 \times 10^{-7}$ \\
Temp 1.5 & +0.010 [\textbf{+0.007}, +0.012] & 0.14 & 95 [88, 101] & $2.1 \times 10^{-7}$ \\
Temp 20, top-50 & +0.010 [\textbf{+0.008}, +0.013] & 0.15 & 101 [94, 110] & $2.3 \times 10^{-8}$ \\
Another problem's reasoning & +0.009 [\textbf{+0.006}, +0.012] & 0.12 & 86 [70, 98] & $3.0 \times 10^{-6}$ \\
Temp 20 & +0.007 [\textbf{+0.001}, +0.013] & 0.09 & 70 [10, 117] & $2.6 \times 10^{-2}$ \\

\midrule
\multicolumn{5}{l}{\textbf{Nemotron-4B -- MATH-500}} \\
\midrule
Temp 0.6 (control) & +0.013 [\textbf{+0.011}, +0.015] & 0.28 & 100 & $2.0 \times 10^{-13}$ \\
Temp 1.0 & +0.013 [\textbf{+0.011}, +0.015] & 0.28 & 100 [96, 103] & $9.7 \times 10^{-14}$ \\
Temp 1.5 & +0.013 [\textbf{+0.011}, +0.015] & 0.28 & 101 [97, 105] & $1.0 \times 10^{-13}$ \\
Temp 20, top-50 & +0.014 [\textbf{+0.012}, +0.016] & 0.30 & 108 [103, 113] & $2.9 \times 10^{-14}$ \\
Another problem's reasoning & +0.009 [\textbf{+0.007}, +0.012] & 0.20 & 75 [63, 84] & $2.5 \times 10^{-9}$ \\
Temp 20 & +0.013 [\textbf{+0.010}, +0.015] & 0.27 & 99 [89, 109] & $1.0 \times 10^{-12}$ \\

\bottomrule
\end{tabular}

 \caption{\textbf{After the perturbation, every arm descends the error gradient again.} Mean alignment $a_t=\cos(u_t,-\nabla\hat E)$ of latent steps after the injection began. Bold: 95\% CI lower bound above zero. $d$: Cohen's $d$ relative to the shuffled-label null. \% of control: alignment relative to the model's own continuation from the same prefixes. $p$: one-sided $t$-test on per-problem means against the shuffled-label null. Effects are small per step ($d\approx 0.1$-$0.3$) but consistent across problems and significant in every setting indicated by $p$-values. $^\dagger$CI includes zero although $p\text{-value}=0.03$ indicating the statistical significance of positive gradient alignment.}
\label{tab:direction_after}
\end{table}

\begin{table}[p]
\centering
\small
\setlength{\tabcolsep}{5pt}
\renewcommand{\arraystretch}{1.1}

\begin{tabular}{lrrrr}
\toprule
Perturbation type & $a_t$ [95\% CI] & Cohen's $d$ & $\Delta$ vs.\ control [95\% CI] & $p$-value \\
\midrule

\multicolumn{5}{l}{\textbf{R1-1.5B -- MATH-500}} \\
\midrule
Temp 0.6 (control) & +0.018 [\textbf{+0.013}, +0.023] & 0.21 & -- & -- \\
Temp 1.0 & +0.017 [\textbf{+0.011}, +0.023] & 0.20 & -0.000 [-0.003, +0.003] & $4.06 \times 10^{-1}$ \\
Temp 1.5 & +0.008 [-0.000, +0.016] & 0.08 & -0.009 [-0.015, -0.002] & $1.1 \times 10^{-2}$ \\
Temp 20, top-50 & -0.007 [-0.026, +0.014] & -0.08 & -0.025 [-0.043, -0.004] & $1.8 \times 10^{-2}$ \\
Another problem's reasoning & -0.009 [-0.026, +0.009] & -0.10 & -0.027 [-0.042, -0.010] & $4.0 \times 10^{-3}$ \\
Temp 20 & -0.007 [-0.049, +0.046] & -0.04 & -0.025 [-0.066, +0.025] & $1.66 \times 10^{-1}$ \\

\midrule
\multicolumn{5}{l}{\textbf{R1-1.5B -- GPQA-Diamond}} \\
\midrule
Temp 0.6 (control) & +0.013 [\textbf{+0.006}, +0.020] & 0.18 & -- & -- \\
Temp 1.0 & +0.010 [\textbf{+0.003}, +0.016] & 0.12 & -0.003 [-0.007, +0.000] & $6.2 \times 10^{-2}$ \\
Temp 1.5 & +0.001 [-0.015, +0.016] & -0.03 & -0.012 [-0.029, +0.003] & $8.8 \times 10^{-2}$ \\
Temp 20, top-50 & +0.003 [-0.007, +0.013] & 0.01 & -0.010 [-0.019, -0.002] & $2.9 \times 10^{-2}$ \\
Another problem's reasoning & -0.001 [-0.014, +0.011] & -0.04 & -0.014 [-0.027, -0.002] & $2.1 \times 10^{-2}$ \\
Temp 20 & -0.013 [-0.051, +0.020] & -0.16 & -0.026 [-0.063, +0.006] & $9.4 \times 10^{-2}$ \\

\midrule
\multicolumn{5}{l}{\textbf{R1-1.5B -- StateBench}} \\
\midrule
Temp 0.6 (control) & +0.012 [\textbf{+0.003}, +0.021] & 0.17 & -- & -- \\
Temp 1.0 & +0.007 [-0.001, +0.015] & 0.11 & -0.004 [-0.008, -0.001] & $1.9 \times 10^{-2}$ \\
Temp 1.5 & -0.003 [-0.019, +0.014] & 0.00 & -0.015 [-0.026, -0.003] & $1.7 \times 10^{-2}$ \\
Temp 20, top-50 & -0.006 [-0.017, +0.006] & -0.05 & -0.017 [-0.028, -0.006] & $4.0 \times 10^{-3}$ \\
Another problem's reasoning & +0.001 [-0.007, +0.010] & 0.02 & -0.010 [-0.015, -0.006] & $2.6 \times 10^{-4}$ \\
Temp 20 & +0.001 [-0.025, +0.031] & 0.07 & -0.012 [-0.034, +0.014] & $1.81 \times 10^{-1}$ \\

\midrule
\multicolumn{5}{l}{\textbf{Qwen3-4B -- MATH-500}} \\
\midrule
Temp 0.6 (control) & +0.014 [\textbf{+0.009}, +0.020] & 0.22 & -- & -- \\
Temp 1.0 & +0.014 [\textbf{+0.009}, +0.020] & 0.22 & +0.000 [-0.001, +0.001] & $5.42 \times 10^{-1}$ \\
Temp 1.5 & +0.014 [\textbf{+0.009}, +0.020] & 0.22 & -0.000 [-0.001, +0.001] & $4.69 \times 10^{-1}$ \\
Temp 20, top-50 & +0.000 [-0.008, +0.010] & 0.00 & -0.014 [-0.020, -0.007] & $2.3 \times 10^{-4}$ \\
Another problem's reasoning & +0.004 [-0.005, +0.014] & 0.05 & -0.010 [-0.018, -0.002] & $1.0 \times 10^{-2}$ \\
Temp 20 & -0.008 [-0.026, +0.011] & -0.09 & -0.022 [-0.039, -0.004] & $1.2 \times 10^{-2}$ \\

\midrule
\multicolumn{5}{l}{\textbf{Nemotron-4B -- MATH-500}} \\
\midrule
Temp 0.6 (control) & +0.013 [\textbf{+0.010}, +0.016] & 0.30 & -- & -- \\
Temp 1.0 & +0.013 [\textbf{+0.010}, +0.015] & 0.28 & -0.000 [-0.001, +0.000] & $7.1 \times 10^{-2}$ \\
Temp 1.5 & +0.012 [\textbf{+0.010}, +0.015] & 0.28 & -0.001 [-0.001, +0.000] & $5.1 \times 10^{-2}$ \\
Temp 20, top-50 & -0.004 [-0.008, \textbf{-0.000}] & -0.10 & -0.017 [-0.021, -0.012] & $9.9 \times 10^{-9}$ \\
Another problem's reasoning & +0.003 [-0.000, +0.007] & 0.05 & -0.010 [-0.014, -0.006] & $3.3 \times 10^{-5}$ \\
Temp 20 & -0.008 [-0.014, \textbf{-0.002}] & -0.19 & -0.021 [-0.028, -0.014] & $1.8 \times 10^{-6}$ \\

\bottomrule
\end{tabular}

\caption{\textbf{Perturbations reduce alignment with the error gradient relative to the unperturbed control.} Mean alignment $a_t=\cos(u_t,-\nabla\hat E)$ of latent steps during the perturbation, reported with 95\% confidence intervals. Cohen's $d$ measures the standardized alignment effect. $\Delta$ vs.\ control reports the absolute difference in alignment from the temperature-0.6 control using the same prefixes, with 95\% confidence intervals. $p$-values report the statistical significance of the difference from control. The general trend is as temperatures increase mean alignment decreases and off policy arms are at chance or below. }
\label{tab:direction_during}
\end{table}

\begin{figure}
    \centering
    \includegraphics[width=\linewidth]{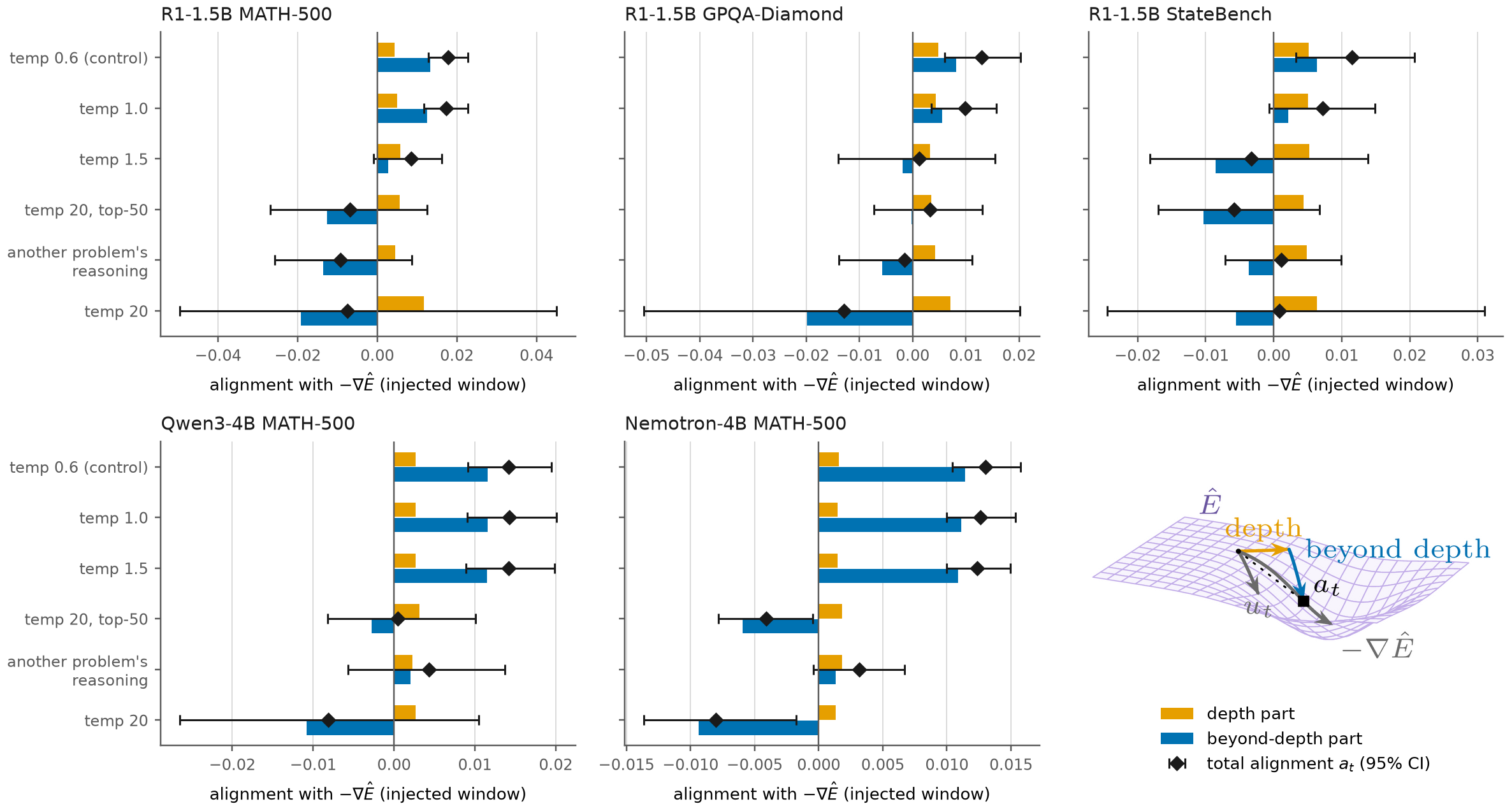}
    \caption{Alignment $a_t$ in the perturbation window split into its
  depth part (gold) and beyond-depth part (blue) as specified in Equation \ref{eq:split}. The two bars sum to $a_t$ shown as a black diamond with 95\% CIs.
  As expected, the depth part during the perturbation window increases, as more tokens are being sampled with each step. However, as you sample off-policy tokens, the total alignment goes below zero, because the residual part (blue bars) go up the error gradient and are larger than the depth direction.
  }
    \label{fig:decomp_local}
\end{figure}

\begin{figure}
    \centering
    \includegraphics[width=\linewidth]{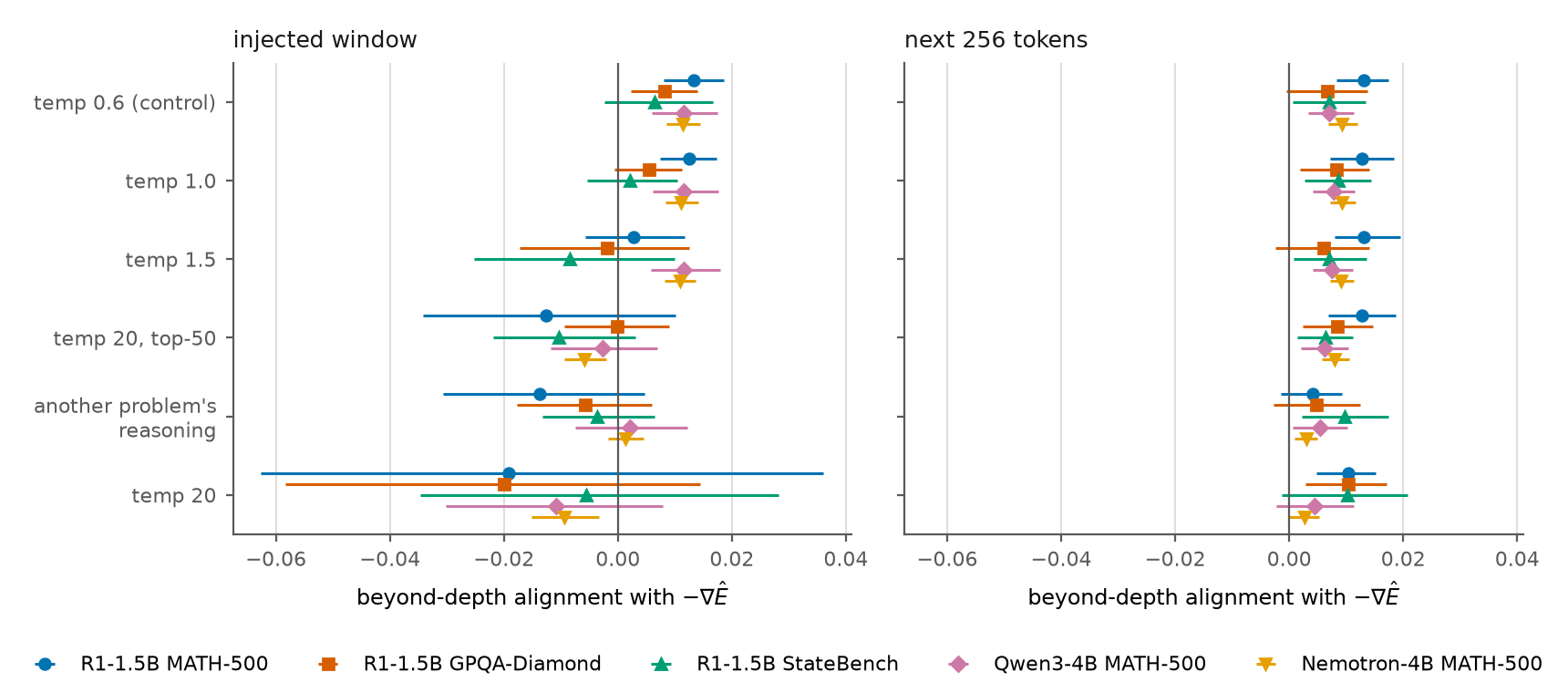}
    \caption{\textbf{Off-policy steps stop descending but recover once on-policy steps resume.} Beyond-depth component of alignment (Equation \ref{eq:split}) during the perturbation window (left) and after (right). 95\% CIs over problems, for each model and dataset are indicated. During the window, the model's own tokens keep descending along the part of $-\nabla\hat{E}$ that depth does not explain, while off-policy tokens fall to zero or below. Alignment falls with sampling temperature, most sharply at temperature 20. Once the model resumes low temperature sampling, the beyond-depth alignment of every arm returns above zero.}
    \label{fig:beyond_depth_alignment}
\end{figure}

\begin{figure}
    \centering
    \includegraphics[width=0.82\linewidth]{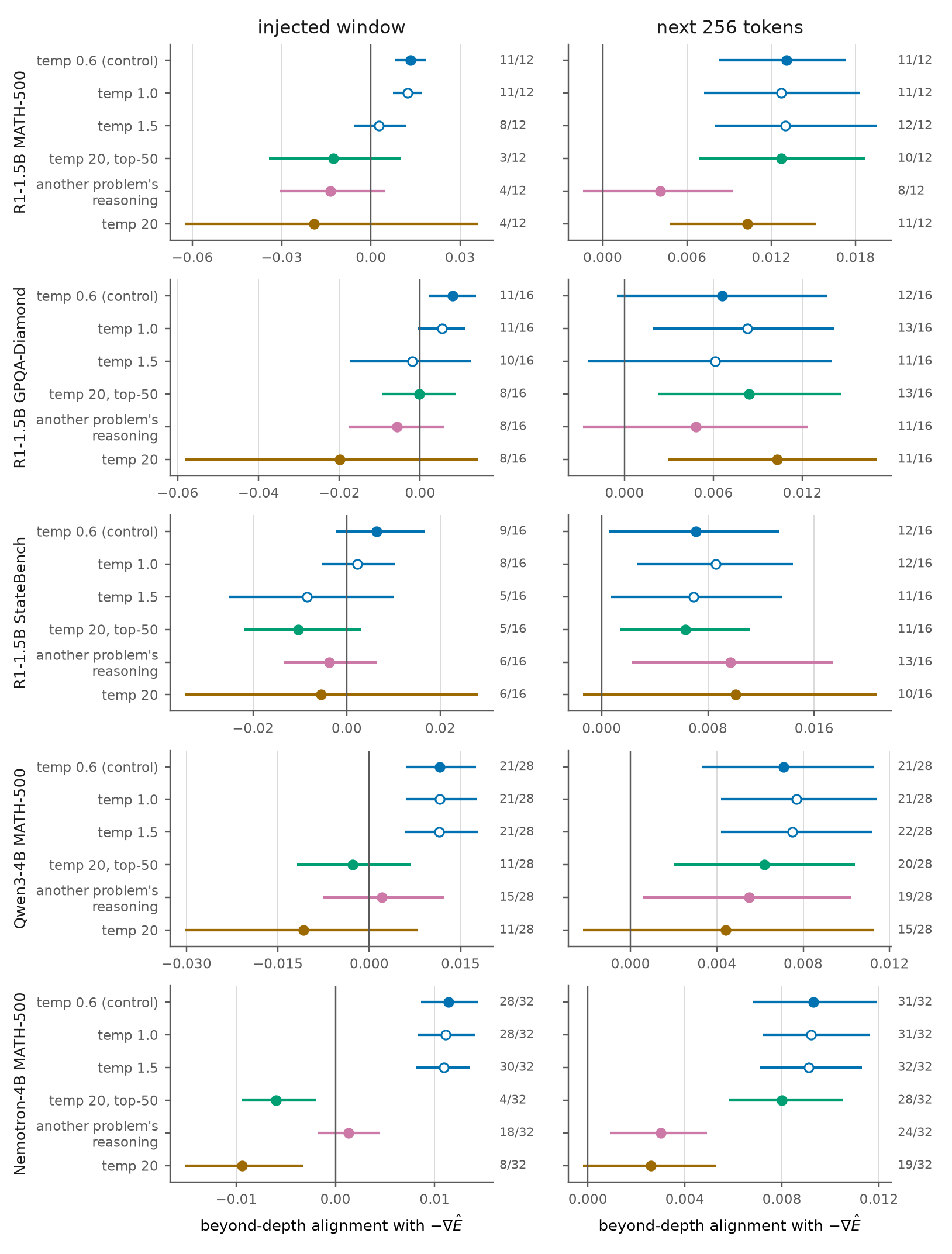}
    \caption{\textbf{Off-policy alignment breakdown.} Alternate visualization of Figure \ref{fig:beyond_depth_alignment} separated by model and dataset.}
    \label{fig:beyond_depth_alignment_breakdown}
\end{figure}




\clearpage
\section{Token scan: exploration and exploitation}
\label{app:token_scan}

\begin{figure}[ht]
    \centering
    \includegraphics[width=\linewidth]{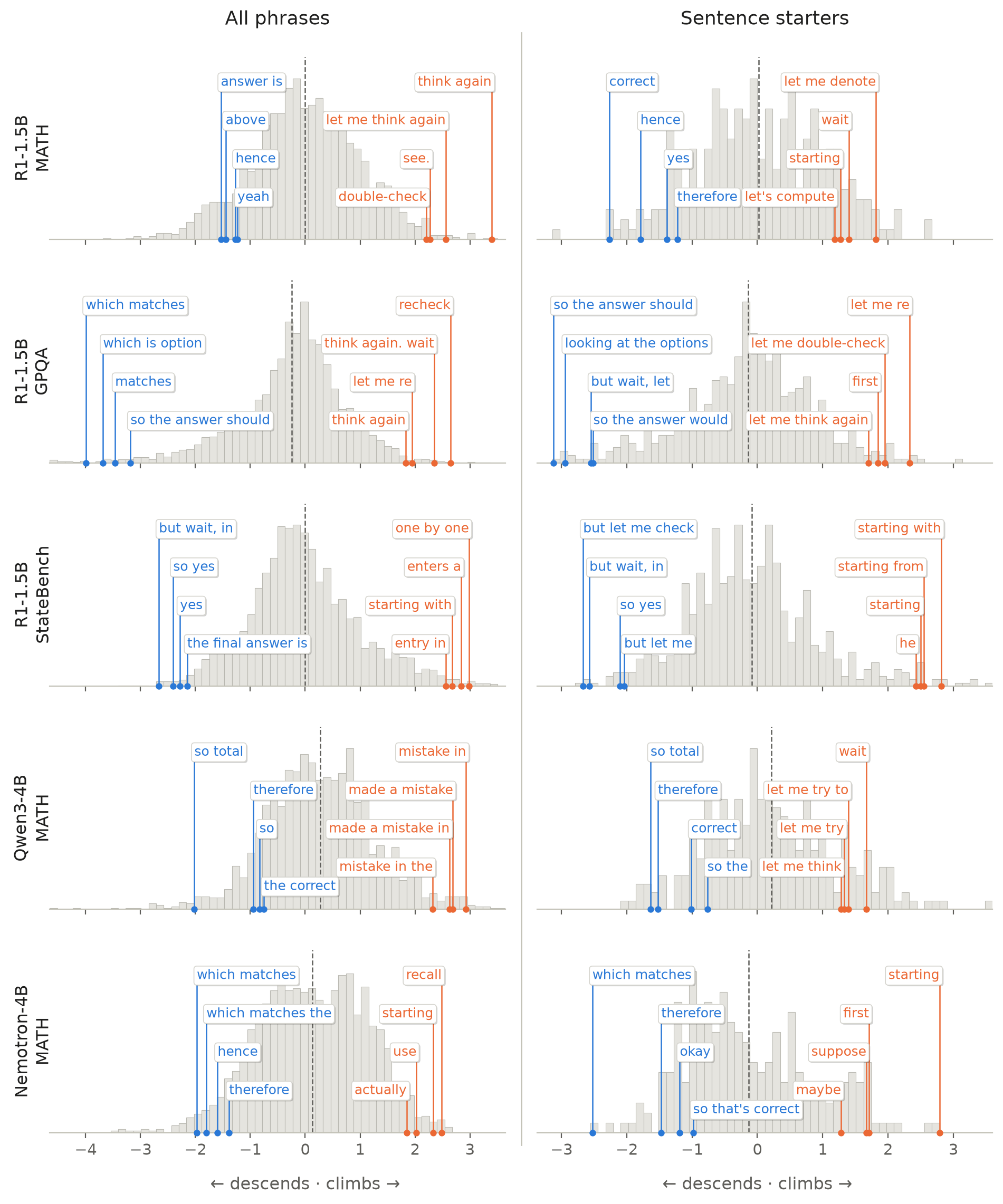}
    \caption{\textbf{Phrases with largest consistent effects across models.}  Histograms of the standardized effect of every phrase (dashed: mean), with the four strongest consistent climbers and descenders labeled. Some wording is domain-specific such as "which matches option" in GPQA, or "starting from" in the state tracking task.}
  \label{fig:tokenscan_individual}
\end{figure}

\begin{figure}[ht]
    \centering
    \includegraphics[width=\linewidth]{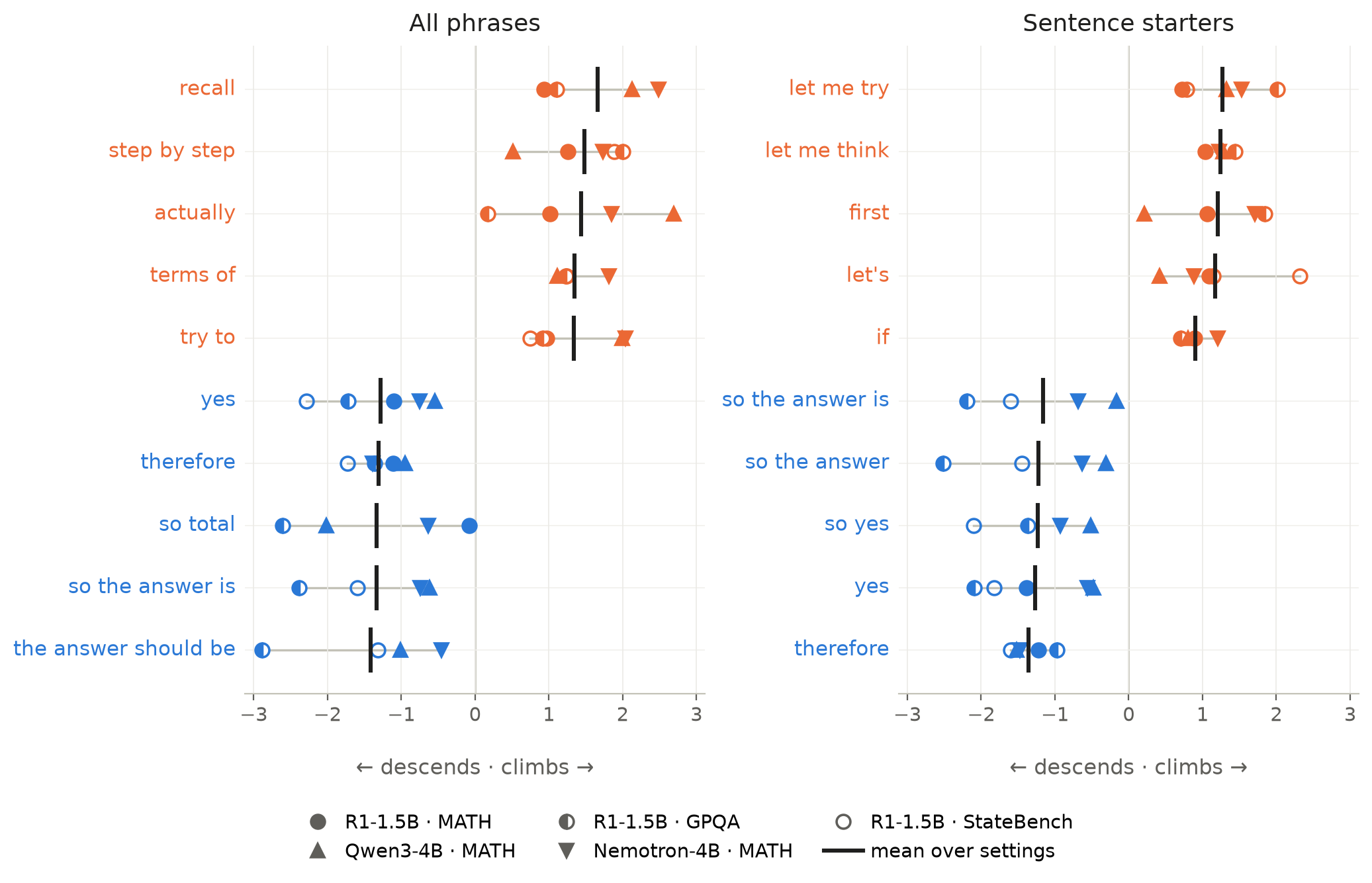}
    \caption{\textbf{Phrases with consistent effects across all models and datasets.} Shown are the five climbing and five descending phrases with the largest mean effect, among those with the same sign in $\geq 75\%$ of problems across all settings. Effect is comparable across settings by standardized by standard deviation within each setting. These qualitative examples show that committing phrases descend and re-planning phrases climb across models and tasks.}
    \label{fig:shared_token_scan}
\end{figure}

\begin{figure}[!htbp]
    \centering
    \includegraphics[width=\linewidth,height=0.5\textheight,keepaspectratio]{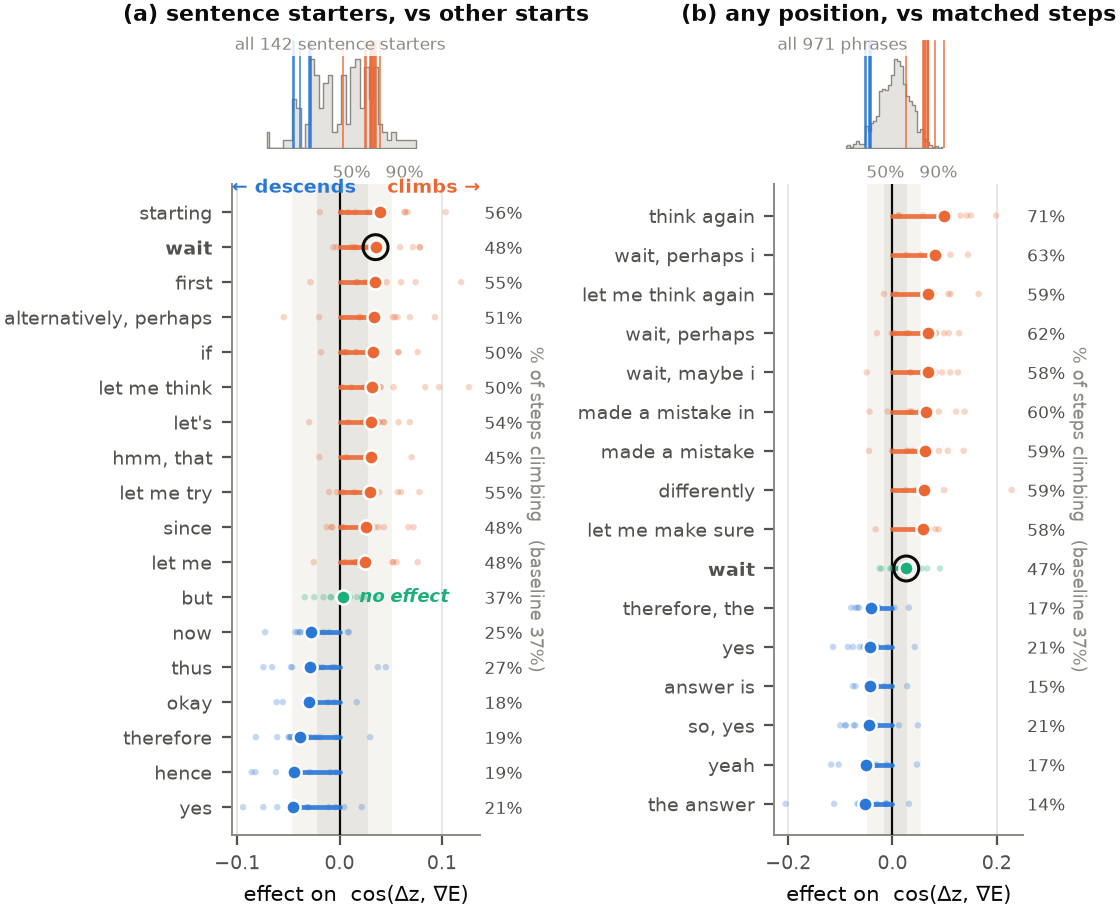}
    \caption{\textbf{Token scan: exploration and exploitation.} Token and phrase associations with latent step direction.}
    \label{fig:token_scan_appendix}

\par\medskip
    \includegraphics[width=0.9\linewidth,height=0.36\textheight,keepaspectratio]{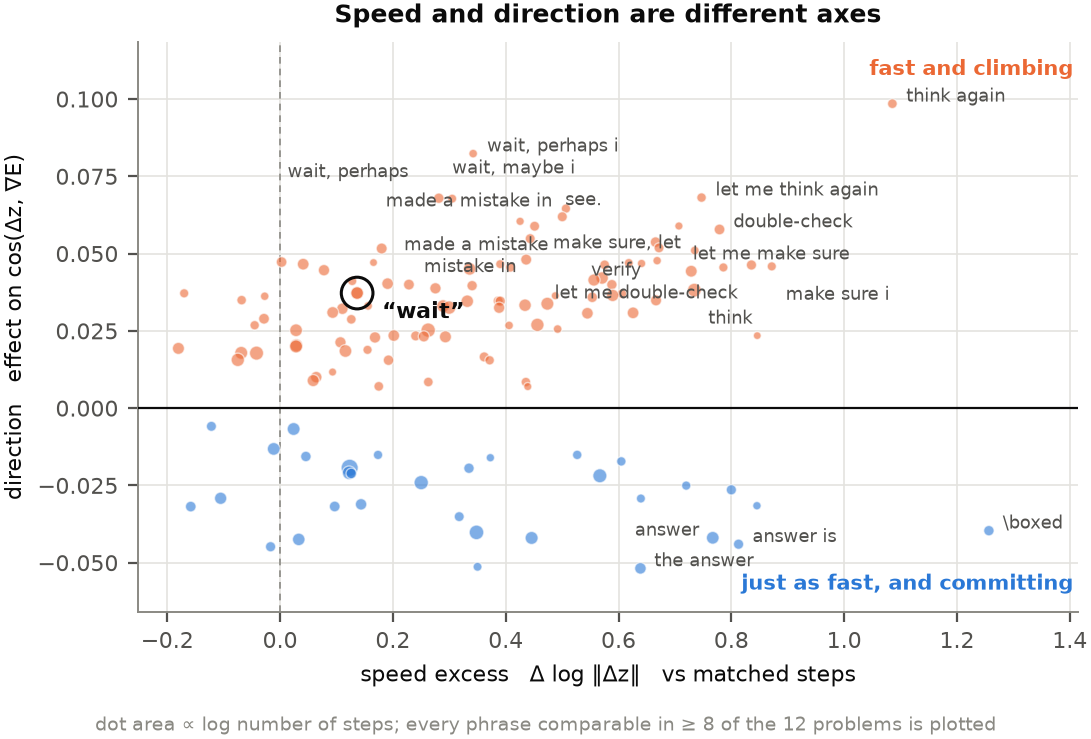}
    \caption{\textbf{Token-scan scatter plot.} Complementary visualization of the token-scan analysis in Figure~\ref{fig:token_scan_appendix}.}
    \label{fig:token_scatter_appendix}
\end{figure}

\clearpage
\section{Reasoning Phrase Causal Effects.}

To show that phrases have causal effect on the reasoning state rather than co-occur with its movement, we inject phrases in random places and observe the effect on gradient alignment. 

\begin{figure}[ht]
    \centering
    \includegraphics[width=\linewidth]{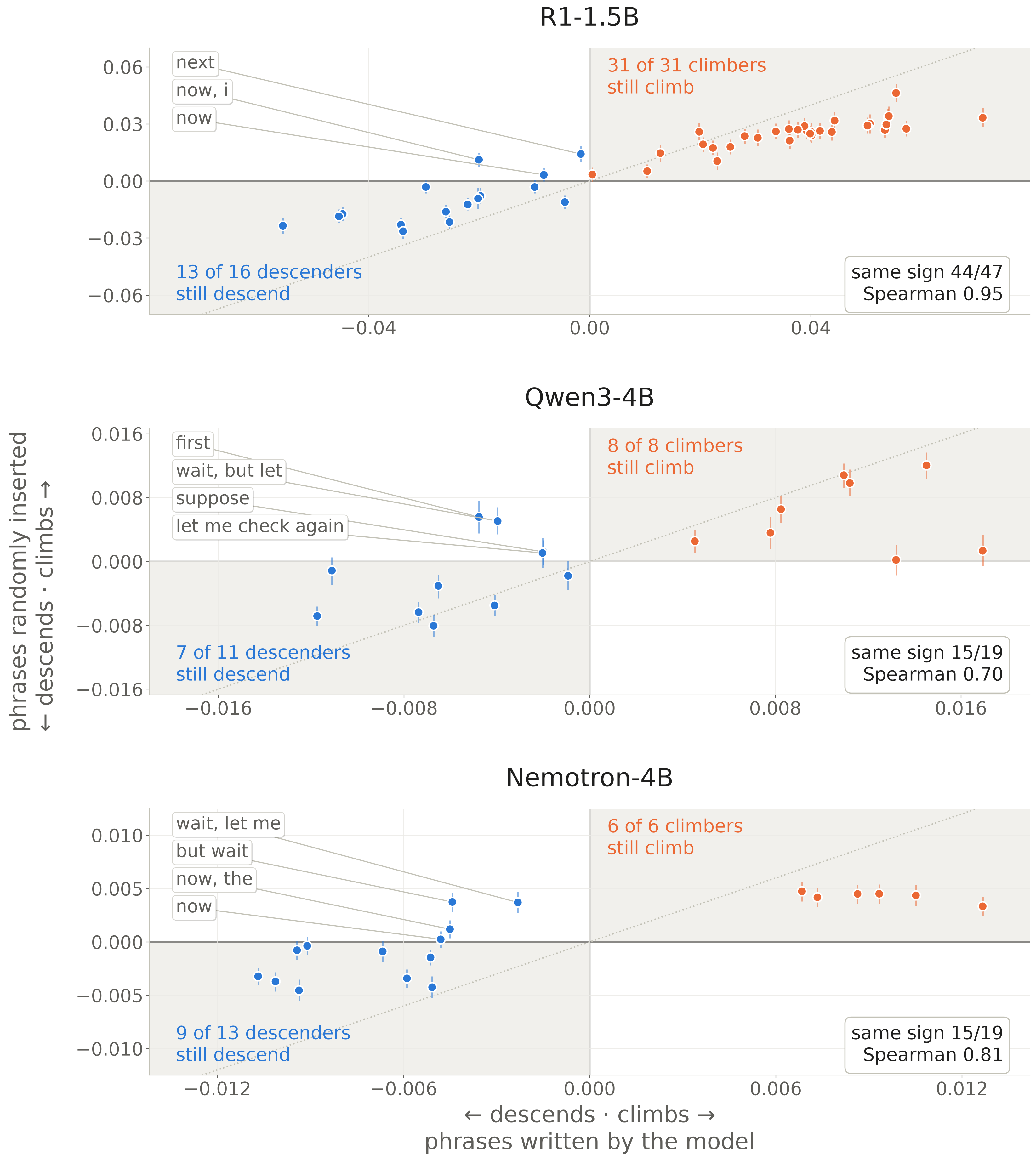}
    \caption{\textbf{Inserted phrases move the state in the same way as when the model writes them.} Sentence starters with a consistent effect on one set of problems are inserted at random sentence starts in held-out problems. Both axes are relative to a random sentence starter from the same trace. The sign is preserved for 44/47, 15/19 and 15/19 phrases (Cohen's $\kappa=0.85,0.60,0.59$). All flips are weakly descending phrases (which are boxed and labeled in the figure).}
  \label{fig:inject_sstart}
\end{figure}

On one set of problems we select every sentence-starting phrase whose gradient alignment $a_t$ has a consistent sign (same sign on $\geq 75\%$ of problems). On a disjoint set of problems we insert each phrase at randomly chosen sentence starts. We compare the step across the inserted phrase with the step across a random sentence starter taken from the same trace and inserted at the same position (Figure~\ref{fig:inject_sstart}). Both insertions are equally out of place: the control text is about as surprising to the model as the phrases ($-6.4$ vs $-6.5$ nats/token for R1-1.5B). The comparison therefore isolates the content of the phrase from the cost of being edited into the trace.

Inserted phrases push the state in the same direction as when the model writes them: 44/47 phrases keep their sign for R1-1.5B (Spearman $0.95$), and 15/19 for both Qwen3-4B (Spearman $0.70$) and Nemotron-4B (Spearman $0.81$). Every climbing phrase still climbs (31/31, 8/8, 6/6). All sign flips are descending phrases. This is likey due to a bias we showed in \ref{fig:grad_align_overview}, where inserting off policy-tokens tends to push trajectories up gradients, thus flipping slightly descending phrases into ascending.

\begin{figure}[ht]
    \centering
    \includegraphics[width=\linewidth]{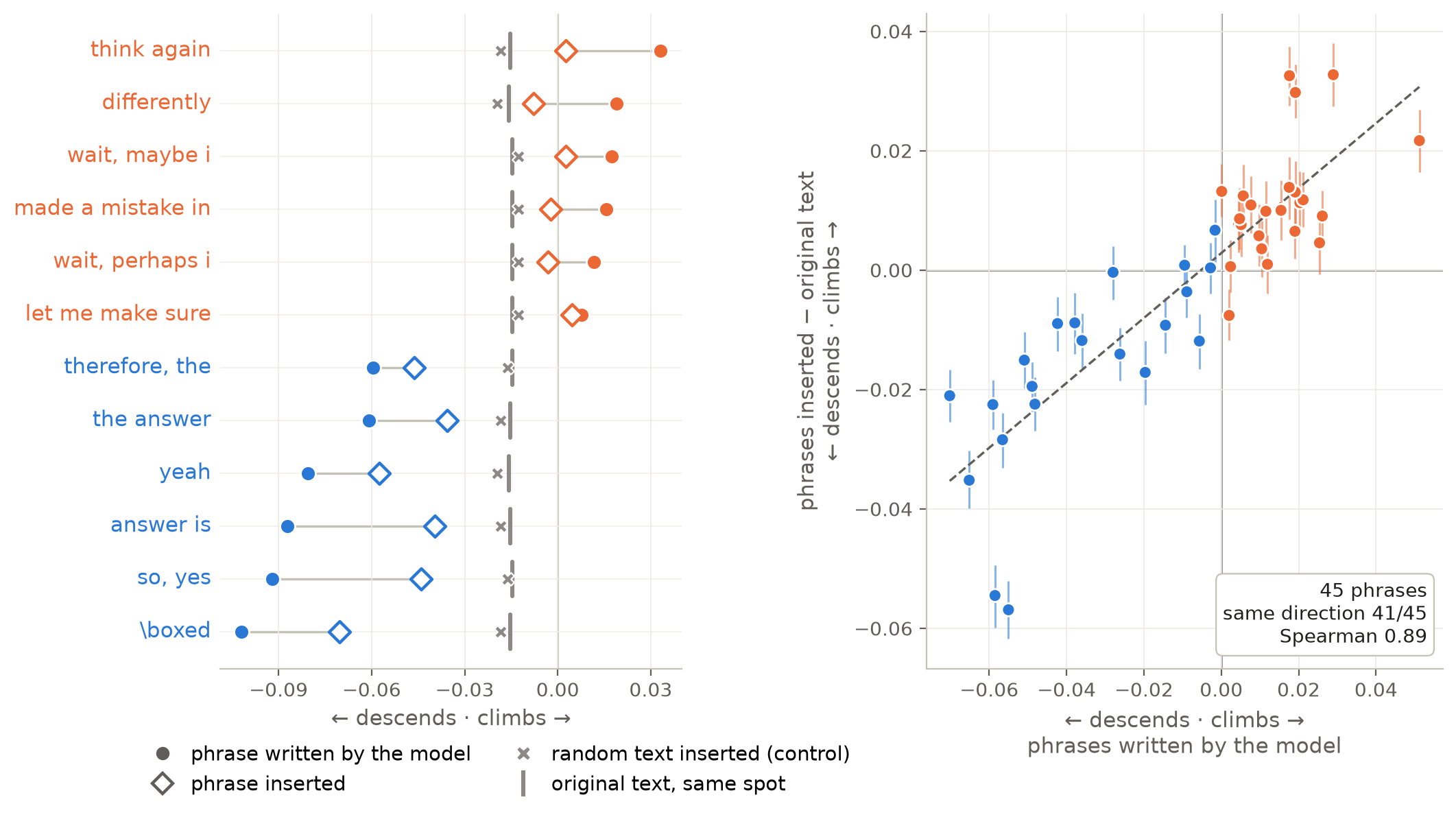}
    \caption{\textbf{Randomly inserted phrases move the state in R1-1.5B the same way as when the model writes them.} Any phrase with a consistent effect on one set of problems are inserted at random positions in held-out problems. Both axes are relative to a random sentence starter from the same trace. The sign is preserved for 41/45 phrases.}
    \label{fig:token_scan_causal_r1}
\end{figure}

For R1-1.5B we also insert phrases at random word boundaries and compare with the original text at the same position (Figure~\ref{fig:token_scan_causal_r1}). Climbing phrases are pushed up and committing phrases down. The inserted effect is smaller than the natural one but has the same sign for 41/45 phrases (Spearman $0.89$).

\clearpage
\section{Speed: the flow slows with depth, not with the landscape}
\label{app:speed}

\begin{table}[ht]
\centering\small
\caption{\textbf{Latent speed is highly correlated with depth, in every model and domain.} Speed $v_t=\lVert z_{t+4}-z_t\rVert/4$ at every error-probe state. We fit ridge regressions predicting $\log v_t$ from (i)~depth $\log t$, (ii)~the error $E$ alone, and (iii)~depth and $E$ together ($\Delta R^2$ over depth). The last column predicts the speed of the layer $L{-}2$ hidden state from depth. Out-of-sample $R^2$ is measured on held-out traces, fitted per problem, and we report the median over problems. We see depth explains most of the latent speed, $E$ adds nothing beyond depth, and the hidden-state speed does not follow depth well at all.}
\label{tab:speed_clock}
\begin{tabular}{lcccc}
\toprule
& \multicolumn{3}{c}{latent $z_t$} & hidden $h_t$\\
\cmidrule(lr){2-4}\cmidrule(lr){5-5}
Model / data & $R^2$(depth) & $R^2$($E$) & $\Delta R^2(+E)$ & $R^2$(depth)\\
\midrule
R1-1.5B MATH-500 & 0.91 & 0.43 & +0.000 & 0.09\\
R1-1.5B GPQA & 0.90 & 0.29 & +0.000 & 0.04\\
R1-1.5B StateBench & 0.84 & 0.07 & +0.001 & 0.05\\
Qwen3-4B MATH-500 & 0.82 & 0.36 & -0.000 & 0.02\\
Nemotron-4B MATH-500 & 0.80 & 0.42 & +0.001 & 0.02\\
\bottomrule
\end{tabular}
\end{table}

\begin{figure}[!htbp]
\centering
\includegraphics[width=0.9\linewidth,height=0.36\textheight,keepaspectratio]{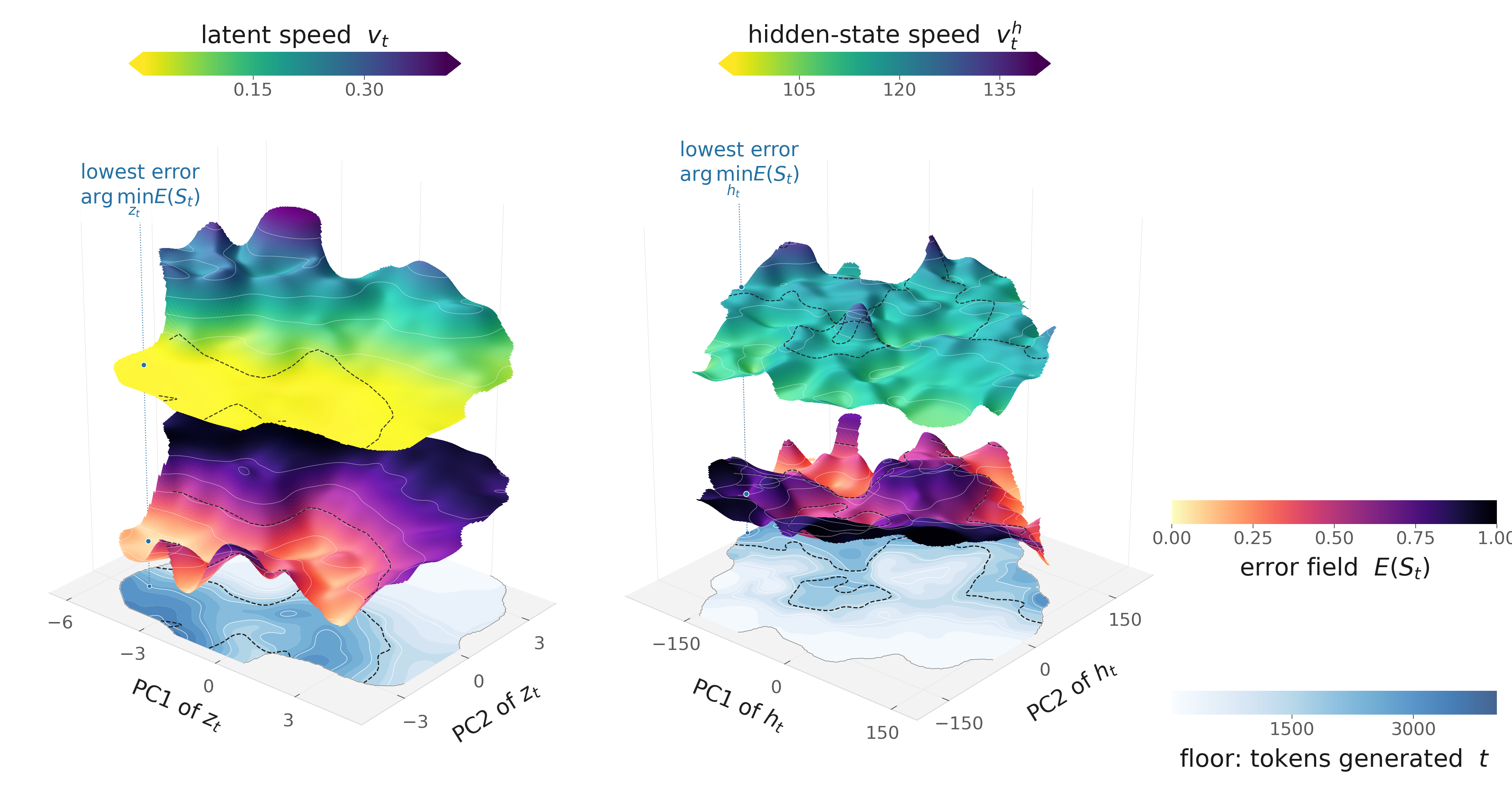}
\caption{\textbf{Latent speed from the KV-VAE encoder compared with speed computed from hidden states.} In this example, the hidden-state representation matches the error manifold less closely than the KV-VAE representation.}
\label{fig:fields_side_stack}
\end{figure}

\begin{figure}[!htbp]
\centering
\includegraphics[width=\linewidth,height=0.36\textheight,keepaspectratio]{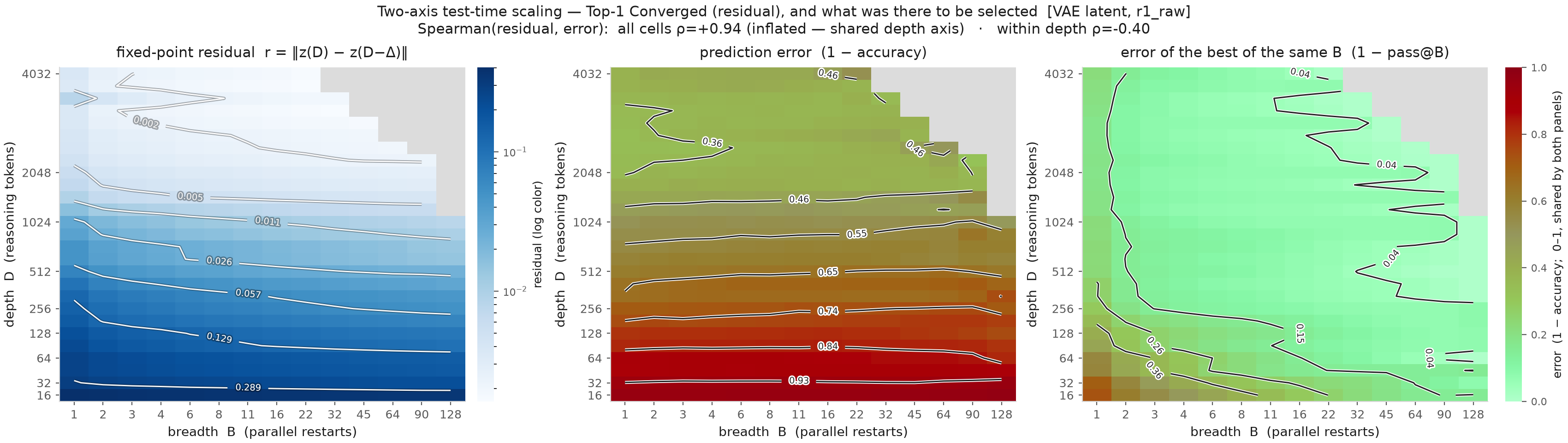}
\caption{\textbf{Two-axis test-time scaling.} Residual speed and best-of-$B$ error,
$1-\mathrm{pass}@B$, across reasoning depth and sampling breadth. Level sets
compare how the two quantities vary with depth and breadth.}
\label{fig:residual_bxd}
\end{figure}

\begin{figure}[!htbp]
\centering
\includegraphics[width=\linewidth,height=0.36\textheight,keepaspectratio]{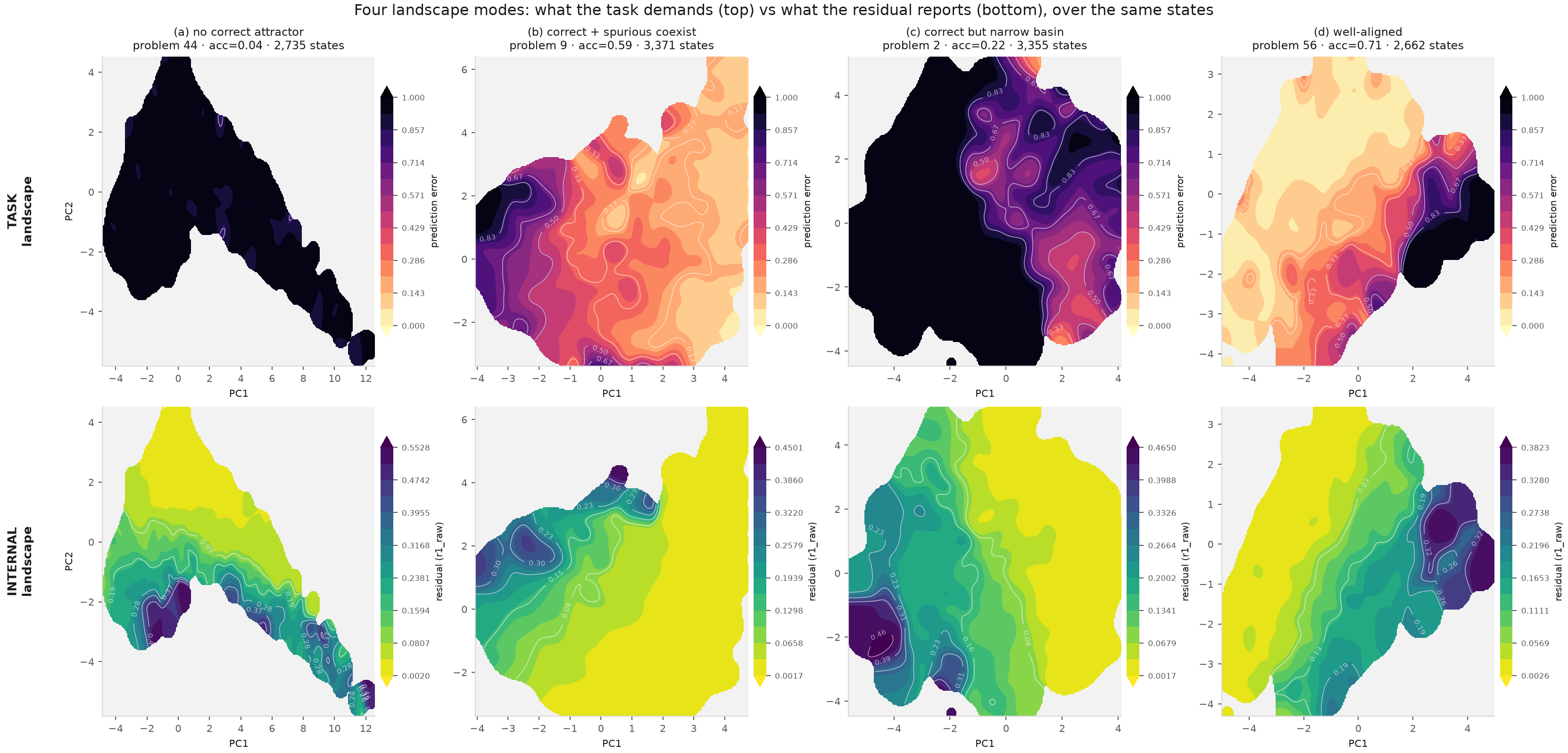}
\caption{\textbf{Four landscape modes: task landscape (top) vs internal
landscape (bottom), over the same states.} Column $j$ is one problem. The
equilibrium claim is that the two rows should look alike. Note column (a): the
task landscape is featureless---nothing is ever correct anywhere---yet the
residual reports a confident, well-organized gradient. It is reporting depth,
and depth is meaningless there.}
\label{fig:failure_modes}
\end{figure}

\section{RL training Setup}
\label{app:rl}

\paragraph{Setup.}
We train Qwen3-4B with GRPO on 2{,}048 problems from the MATH training split (no overlap with the
MATH-500 problems below), in a single-turn setting: the question is the only user message, and the reward is 1 if the last
\verb|\boxed{}| after \texttt{</think>} matches the answer. Batches have 16 problems $\times$ 32
samples, the learning rate is a constant $10^{-6}$, and 128 steps make one pass over the set. Over
training the per-sample reward rises from $0.81$ (steps 0--15) to $0.90$ and levels off around step
50, and truncation at the 8{,}192-token cap falls from $15.7\%$ to $6.1\%$ and the median response shortens from 2{,}632 to 1{,}496 tokens. We study
checkpoints at steps 31, 95 and 127. For each, the base VAE is fine-tuned (warm start, 180 steps) on
that checkpoint's own rollouts from the preceding 16 steps, with the checkpoint as the frozen model.
The fine-tunes reach a validation ELBO of within 0.1 of the VAE for the base model.

\paragraph{Error fields.}
Each checkpoint generates 64 traces ($T = 0.6$, 4{,}096-token cap) on the same frozen 32 random
MATH-500 problems. Every 8 reasoning tokens we force \texttt{</think>} and the prefix
\emph{Then my answer is} \verb|\boxed{|, sample four completions, and grade them; the latent at the same
prefix comes from that checkpoint's VAE, so the two fields join per state without interpolation. Per
problem the states are projected onto their own top two PCs and $E$ is smoothed with the kernel of
Figure~\ref{fig:4_fields}. A basin is a connected region in the bottom $20\%$ of the smoothed field
(at least 20 grid cells), and fields with range below $0.15$ are treated as flat.

\end{document}